\documentclass[10pt,twocolumn,letterpaper]{article}

\usepackage{wacv}              

\usepackage{tabularx}
\usepackage{ragged2e}
\usepackage{multirow}
\usepackage{float}
\usepackage{svg}
\usepackage{threeparttable}
\usepackage{longtable}

\newcolumntype{R}{>{\RaggedRight\arraybackslash}X}

\definecolor{wacvblue}{rgb}{0.21,0.49,0.74}
\usepackage[pagebackref,breaklinks,colorlinks,allcolors=wacvblue]{hyperref}

\def\wacvPaperID{*****} 
\def\confName{WACV}
\def\confYear{2027}

\title{Towards Performance Evaluation of Object Tracking \\ for Rapid Drone Motion in LWIR}

\author{%
  Artem Siryk$^{1}$ \quad Roman Pflugfelder$^{1,3}$ \quad Andraz Frelih$^{2}$ \quad Daniel Cremers$^{1}$ \quad Florian Holzapfel$^{2}$\\
  Technical University of Munich\\
  $^{1}$School of Computation, Information and Technology \quad $^{2}$School of Engineering and Design\\
  85748 Garching near Munich, Germany\\
  $^{3}$AIT Austrian Institute of Technology, 1210 Vienna, Austria \\
  {\tt\small \{artem.siryk, andraz.frelih\}@tum.de} \quad
  {\tt\small roman.pflugfelder@\{tum.de|ait.ac.at\}}
  \thanks{Preprint. Not peer reviewed.}
} 

\begin{document}
\maketitle
\begin{abstract}
    The ability to track rapidly moving drones in real time using Long-Wave Infrared (LWIR) videos is crucial for civil and military applications. Unfortunately, the behavior of current algorithms on tiny, rapidly moving targets in thermal video has rarely been studied on embedded hardware.
    This work therefore evaluates 16 trackers, from correlation filters to Siamese networks and a Transformer. Due to the scarcity of representative LWIR drone footage at the time of writing, this work in a first step varies target size and, separately, simulates rapid motion by temporal sub-sampling on two custom LWIR videos. The evaluation uses OpenVOT, our public fork of the VOT toolkit, with a corrected expected average overlap, crash recovery and failure-rate heatmaps. To test the real-time (60 FPS) requirement, speed was measured on an NVIDIA Jetson Orin NX at 15\,W and 25\,W.
    As a first result, at the original frame rate the deep learning trackers lose the target at most once on our videos, whereas KCF, MOSSE and ASMS are re-initialized 20 to 65 times per sequence, and CSRT, MIL and Boosting crash when started on drones below a 6-pixel diagonal; from a 12-pixel diagonal, every tracker can report a box that fits the target.
    At 25\,W, NanoTrack is the only deep learning tracker above 60 FPS (65 FPS), but it follows the target only up to a sub-sampling rate of 12, whereas the correlation filters lose it at rates of 2 to 6.
    Of the deep learning trackers, only SiamRPN++, at 45 FPS, shows no track loss up to the highest rate tested, 15. 
    We repeat the evaluation on four public thermal anti-UAV benchmarks (1,147 sequences, 687 distinct), where, without sub-sampling, the Siamese trackers lose the target about ten times as often above 0.8 diagonals of motion per frame as at 0.4 to 0.8. Rapid motion therefore remains the main open problem.
\end{abstract}

\tableofcontents
\newpage
\section{Introduction}
\label{sec:intro}
The rapid progress in drone and counter-drone technologies has highlighted the urgent need for low-cost embedded drone tracking, particularly for surveillance, collision avoidance and navigation tasks.
In these applications, trackers currently face significant challenges: (i) substantial variations in target appearance and scale due to abruptly changing zig-zag and high-speed motions; (ii) brief target occlusions, including out-of-field-of-view, caused by the drone's rapid motion, the motion of the camera platform or both; and (iii) the requirement for low-latency and real-time processing up to 60\,Hz.
To ease the difficulties of complex backgrounds, lighting, and weather, thermal cameras are usually the primary input for drone tracking. LWIR imagery provides target contrast outdoors and works effectively at night, because drones usually have a higher temperature profile than the colder air.
Effective algorithms must address all three issues to successfully track a target drone.

Public benchmarks for thermal drone tracking exist: Anti-UAV300~\cite{anti_uav_original}, Anti-UAV410~\cite{anti_uav410}, Anti-UAV600~\cite{anti_uav600} and CST Anti-UAV~\cite{xie2025cst} (see \cref{sec:related-benchmarks}). When we carried out the experiments of this work, however, we were unable to download any of them, and the other datasets we reviewed were unsuitable for thermal tracking. We therefore recorded and annotated two LWIR sequences ourselves and built all experiments on them: segments of different target size serve to study initialization, and temporal sub-sampling simulates rapid motion. Once the four benchmarks could be downloaded, we added them as a cross-check on 1,147 sequences, 687 of them distinct, to test whether the findings hold on independent data.

A critical challenge exists in current tracking research: most studies evaluate state-of-the-art deep learning trackers on high-performance desktop GPUs, optimizing for benchmark accuracy rather than embedded deployability. Even real-time criteria are often tested on data-center scale GPUs, such as NVIDIA A100, which are more than 10 times more powerful than our NVIDIA Jetson Orin board. This focus usually results in a discrepancy between research accomplishments and the practical needs of engineering solutions, which require algorithms that run on low-power hardware, with limited memory and real-time computational constraints, in our work at most 16.7\,ms per frame (60\,FPS, \cref{tab:requirements}). Exceptions measure speed on Jetson boards, but on visible-light video: \citet{fu2023siamese} ran Siamese trackers onboard a Jetson AGX Xavier for tracking from UAVs, and HiT~\cite{kang2023hit} and LiteTrack~\cite{wei2024litetrack} report 61 FPS on a Jetson AGX Xavier and more than 100 FPS on a Jetson Orin NX, respectively.

Moreover, recent research rarely systematically compares lightweight correlation filters~\cite{MOSSE, KCF_Orig, KCF_Improvement} with optimized Siamese networks~\cite{nanotrack, dasiamrpn} on the same embedded device under identical conditions simulating a real-world scenario. This gap in research leaves system designers without empirical guidance for selecting algorithms that strike a balance between tracking accuracy and computational feasibility for actual deployment on aerial platforms.

This work focuses on these two aspects.
Our goal is to assess the performance of object tracking algorithms based on different approaches - from classical correlation filters to modern lightweight neural networks for drone tracking, and explore their potential deployment on embedded hardware. Specifically, we perform an evaluation on NVIDIA Jetson Orin NX (16\,GB) operating in mode 2 (15\,W) and mode 3 (25\,W), comparing 16 tracking algorithms using the VOT toolkit by \citet{VOT2015} for fair evaluation using custom LWIR sequences featuring drones at different scales ($3 \times 3$ to $58 \times 31$ pixels size of an object). We then repeat the evaluation of the 13 trackers that pass this baseline on the four public Anti-UAV benchmarks.

Our contributions are:
\begin{itemize}
    \item An evaluation protocol for tracking at the limits of visual detectability, combining a size-stratified initialization study that identifies the minimum viable target scale with a temporal sub-sampling sweep that isolates sensitivity to rapid apparent motion, both screened by a bounding-box-relative displacement criterion that excludes sequences on which a stationary predictor would score well.
    \item A systematic comparison of 16 trackers spanning correlation filters, online classifiers, Siamese networks and a lightweight transformer, with their speed measured end-to-end on embedded hardware (NVIDIA Jetson Orin NX) rather than on desktop or data-center GPUs.
    \item Two hand-annotated LWIR drone sequences with targets from $3\times3$ to $58\times31$ pixels, which cover the small end of the target sizes found in existing thermal tracking benchmarks under controlled conditions, together with the 51 derived evaluation sequences used in our experiments, which are not public.
    \item OpenVOT, an extended and corrected fork of the VOT toolkit, including a corrected Expected Average Overlap computation (the reference implementation truncates the EAO curve, which favors frequently failing trackers), separation of process crashes from tracking failures, and an automated pipeline for constructing size-stratified and temporally sub-sampled evaluation windows.
    \item Practical takeaways: a $12$-pixel diagonal minimum initialization threshold for the evaluated implementations, the observation that deep trackers retain tiny targets without thermal fine-tuning where correlation filters are re-initialized dozens of times per sequence, the sub-sampling factors and per frame displacement at which each tracker family loses the target.
    \item A cross-check on four public thermal benchmarks (Anti-UAV300, Anti-UAV410, Anti-UAV600 and CST Anti-UAV; 1,147 sequences, 687 of them distinct) with a failure-rate analysis by target size and target motion, which shows the same dependence of track loss on size and motion without size-graded or sub-sampled sequences.
\end{itemize}
\section{Related Work}
\label{sec:related_work}
The specific requirements of this work are summarized in \cref{tab:requirements}.
To reason about these requirements and for a fair comparison of various tracking algorithms in LWIR modalities, a suitable dataset with LWIR sequences is necessary. This is because the results obtained in simulations may not transfer well to a real-world scenario. Therefore, the related works section primarily focuses on datasets and provides background information on approaches used for simulating rapid relative movement between the drone and a camera.

\begin{table}[t] 
\centering
\small
\setlength{\tabcolsep}{4pt}
\caption{System Requirements and Assumptions for the Tracker.}
\label{tab:requirements}
\begin{tabular}{@{}ll@{}}
\toprule

\textbf{Requirement} & \textbf{Description} \\ \midrule
Target Scaling      & Targets from $3 \times 3$-px to full-frame.    \\
Frame Rate          & Real-time ($\geq 60$ FPS) on embedded hardware.        \\
Environment         & Low-clutter scenarios (sky background).           \\
Jitter Tolerance    & Robust to high-frequency platform jitter.         \\
LWIR Performance    & Optimized for the LWIR modality.                  \\
No Reinitialization & Continuous target lock, no external reinit.       \\ 
\bottomrule

\end{tabular}
\end{table}

\subsection{Related Benchmarks}
\label{sec:related-benchmarks}
Highly influential state-of-the-art tracking benchmarks, such as GOT-10k by \citet{got10k} (containing over 10,000 video sequences) and LaSOT by \citet{lasot} (comprising 1,400 sequences with 3.5 million frames), serve as primary sources for pre-training modern deep learning trackers, which was recently complemented by the VastTrack dataset~\cite{peng2024vasttrackvastcategoryvisual} which offers more than 2,000 categories and more than 50,000 sequences.

These datasets comprise various object categories and challenging scenarios, but exclusively feature RGB imagery. Drones account for a negligible fraction of annotated targets, and datasets lack entirely thermal infrared modalities. Consequently, trackers pre-trained on these large datasets may suffer from domain shift when deployed in LWIR applications~\cite{hog_thermal}.

The VOT Thermal Infrared (VOT-TIR) challenge series, initiated in 2015 by \citet{vot_tir2015}, established the first standardized evaluation protocol for short-term tracking in thermal imagery. The founding VOT-TIR2015 benchmark used the LTIR (Linköping TIR) dataset, comprising 20 sequences with an average length of 563 frames, and covers diverse thermal tracking scenarios, including pedestrians, vehicles, and animals. Subsequent editions (VOT-TIR2016, VOT-TIR2017) created by \citet{vot_tir2016} expanded sequence diversity and improved evaluation metrics. Nevertheless, these benchmarks feature almost exclusively ground-based scenes with moderate target scales (typically with diagonals of 30+ pixels), leaving the performance of trackers in scenarios with extreme scales in question. LSOTB-TIR by \citet{lsotb_tir} is a recent and comprehensive thermal benchmark featuring various sequences, including planes, which may be relevant to fixed-wing drone tracking research, helicopters, and other applications. This benchmark published results of various TIR tracking algorithms, including some tested in the scope of our work, hence this benchmark is very relevant to our work.

\begin{figure}[ht]
\centering
\includegraphics[width=\linewidth]{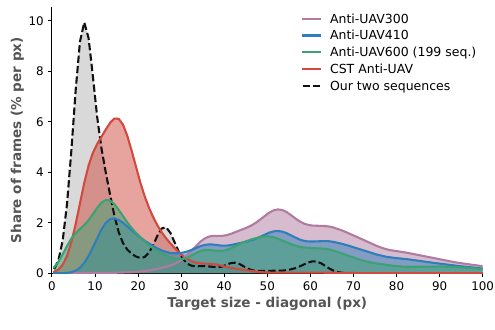}
\caption{Distribution of target sizes (diagonal of the bounding box) in the four public benchmarks and in our two sequences (dashed), computed from the ground-truth annotations of the infrared sequences evaluated in this work.}
\label{fig:datasets_distributions}
\end{figure}

Moreover, the emergence of counter-drone research motivated specialized benchmarks addressing aerial threat tracking. The Anti-UAV series progressed from Anti-UAV300 (318 RGB-T sequence pairs, 580K frames) introduced by \citet{anti_uav_original} to Anti-UAV410 (410 thermal-only sequences, 438K frames) authored by \citet{anti_uav410} and Anti-UAV600 (600 TIR videos, 720K frames) by \citet{anti_uav600}, systematically increasing dataset scale and scenario complexity. These benchmarks capture drones from ground-based sensors with dynamic backgrounds and drones at multiple distances and scales (see \cref{fig:datasets_distributions}). The recently released CST Anti-UAV particularly addresses the tracking of tiny drones in complex scenes, featuring 220 thermal sequences totaling 240,000 frames and extensive frame-level attribute annotations launched by \citet{xie2025cst}. Notably, state-of-the-art trackers achieve only 35.92\% state accuracy on CST Anti-UAV versus 67.69\% on Anti-UAV410, indicating that tracking performance degrades substantially when targets approach sub-20-pixel scales. These works also primarily evaluate trackers on general purpose GPUs and not with the targeted, embedded hardware.

We reviewed all datasets relevant to our work and compare them in \cref{tab:tracking_datasets} and \cref{tab:detection_datasets} of the Appendix. Existing datasets were unsuitable because they focused solely on detection, lacked annotations, thermal data, or were not publicly available. Benchmarks for tracking from a UAV, such as DTB70~\cite{li2017dtb70}, which was built around severe motion of the drone-mounted camera, are not listed: there the drone carries the camera instead of being the target, and the video is visible-light. \citet{fu2023siamese} evaluate Siamese trackers on six of them. The Anti-UAV benchmarks~\cite{anti_uav_original,anti_uav410,anti_uav600,xie2025cst} come closest to our setting, but at the time of our experiments they were either not yet released or hosted on Chinese cloud drives that are difficult to access from outside China. To overcome these limitations, we recorded our videos with the drone flying away from the camera, using an Exosens Microcube LWIR camera. The camera was mounted on a tripod, and the drone moved away in a nearly straight line, staying in the camera's field of view throughout the sequence. Sequences were annotated and reversed to simulate an approaching drone. The Anti-UAV benchmarks have since become downloadable, and we evaluate on them in \cref{subsec:public_benchmarks}. 

\subsection{Aspects of Simulation and LWIR Domain}
\citet{wang2020temporal} demonstrated that aggressive temporal sub-sampling can paradoxically improve tracking accuracy. By processing only every $n$-th frame and linearly interpolating the intermediate positions, they observed improved accuracy in correlation filter trackers, due to better handling of occlusions that coincided with skipped frames, and reduced drift accumulation. However, more than 10x speedup leads to a drastic performance degradation.
\citet{Henning_2023} studied how the skipping of frames on multi-object tracking impacted the performance in autonomous driving, demonstrating that moderate sub-sampling (up to 50\% frame reduction) yields significant energy savings with minor performance degradation, while aggressive frame dropping beyond 50\% causes a sharp decline. 
In our work, temporal sub-sampling serves a different purpose: simulating the rapid apparent motion induced by high drone velocities. In some applications, the relative velocity between the camera platform and a tracked target can exceed 200 m/s, resulting in significant jumps in object position between consecutive frames that challenge the ability to accurately predict an object's position, even at high camera frame rates. By fairly testing trackers with speedup factors up to 15x, we evaluate their robustness in relation to the speedup that characterizes high relative velocity. 

There is limited literature on LWIR visual object tracking, as cameras are costly and their applications are relatively niche. Most works either focus on target detection, are outdated, or use simple, traditional statistical approaches. Alternatively, they employ models with dozens of millions of parameters, requiring a couple of powerful GPUs for inference. A study on feature representation~\cite{hog_thermal} suggests that using HOG may not be the most accurate approach for various DCF trackers in the LWIR setting. Instead, it proposes learning infrared-specific filters using a CNN architecture for an infrared classification task. This could explain why the performance of the CSRT tracker~\cite{CSRT} is affected. \citet{deep_tir_features} also demonstrate the importance of specifically learned deep TIR features, using VOT-TIR2017 and synthetic data generated from RGB sequences, and show that this approach outperforms handcrafted features. This work solely focuses on evaluating state-of-the-art trackers and does not develop new methods for the LWIR domain.
\section{Experimental Methodology}
\label{sec:experimental-methodology}
We used CVAT by~\citet{boris_sekachev_2020_4009388} for dataset annotation. We chose the first sequence to be 900 frames, ranging from medium ($24 \times 14$) to moderately large ($58 \times 31$), and we call it \textbf{Video sequence 1}. The second one was 5,400 frames, each annotated by hand, which featured a drone from $3 \times 3$ pixels to $24 \times 13$ pixels, and was called \textbf{Video sequence 2}. The first sequence began with the target drone groundtruth bounding box being approximately $24 \times 14$ pixels, a moderately challenging tracking scenario. We selected the second sequence as significantly more difficult, initializing tracking algorithms with the drone as small as $3 \times 3$ pixels to test them across different conditions. This size difference allowed for the evaluation of tracker sensitivity to the initial target scale and their ability to handle tiny objects that approach the limits of visual detectability. 

We ran the benchmarks of Experiments 1 through 4 on the NVIDIA Jetson Orin NX 16 GB board. The first experiment, from start to finish, was conducted in power mode 2 (15\,W). All other experiments were run in power mode 3 (25\,W).

Requirements for the evaluation framework include the ability to generate plots, export various statistics (including robustness and accuracy), visualize tracker runs, and reinitialize failed trackers. Thus, we used \textbf{OpenVOT toolkit}\footnote{\href{https://github.com/0xfedcafe/openvottoolkit}{\texttt{github.com/0xfedcafe/openvottoolkit}}}, our significantly extended fork of the Visual Object Tracking (VOT) Challenge Toolkit by \citet{VOT_TPAMI}. All differences from the reference toolkit (version 0.9.0) are listed in the OpenVOT documentation\footnote{\href{https://github.com/0xfedcafe/openvottoolkit/blob/master/docs/details/differences.rst}{\texttt{openvottoolkit/docs/details/differences.rst}}}. The VOT Toolkit enables a fair comparison of trackers across the same dataset and provides built-in computation of various important metrics. Many of the utilities in the toolkit are useful for visualizing and processing experiment results, such as latency, predicted bounding boxes, and re-initializations. Also, easily reproducible experiments are a major advantage. By creating a fork, we addressed issues such as reinitialization after tracker process crashes, added video exporting functionality, Frames per Second (FPS) plotting, cumulative crash and failure counts by frame number, heatmap plots in batch experiments, annotated types, fixed crashes in bounding box experiments, and fixed the computation of the Expected Average Overlap, which left out the zero overlaps after a failure (see below).

For the supervised experiment, we rely on the following metrics, automatically computed by the toolkit:
\begin{itemize}
    \item \textbf{Supervised average AR}
    \item \textbf{Supervised EAO curve}
    \item \textbf{Supervised EAO score}
    \item \textbf{Frames per Second}
\end{itemize} 

\textbf{Supervised average AR}: The measure consists of two parts:
\begin{itemize}
    \item Accuracy (A) -- the mean overlap (IoU) between predicted bounding boxes and ground truth on valid frames, in other words, special frame types are excluded, like tracking failure or initialization
    \begin{itemize}
        \item The (re-)initialization frame and the 9 frames after it ($skip\_initialize$), a burn-in ($burnin$) of 10 frames, are excluded as well, so that the initialization does not bias the accuracy.
    \end{itemize}
    \item Robustness (R) -- the number of re-initializations per run, averaged over the repetitions. They are tracking failures, where the IoU between ground truth and predicted bounding boxes is zero, and crashes of the tracker process, which our fork - OpenVOT counts separately and includes in R. Over several sequences, the toolkit reports the mean of these counts weighted by the sequence length\footnote{\href{https://github.com/votchallenge/toolkit/issues/152}{\texttt{votchallenge/toolkit\#152}}}, so R is a count per sequence and not a rate per frame.
    \item Which is used for an AR score, that is plotted as (AR, accuracy):
    $$ AR = exp(-\frac{failures}{sequence\_length} \times sensitivity) $$ where sensitivity is a constant defined in the experiments stack config; in our case, it is the default value, always 30.
\end{itemize}

\textbf{Supervised EAO curve}: Since VOT2015 by ~\citet{VOT2015}, the primary performance measure is the Expected Average Overlap (EAO), which combines per-frame accuracy and failure count. EAO estimates the expected overlap a tracker would achieve on short-term sequences without re-initialization. For a sequence of length $N_s$ frames, a tracker is initialized once, and the average overlap $\Phi_{N_s}$ (including zeros after failure) is computed. 
The per-frame overlap is computed as: 
\[ \phi_t = \frac{|A_t^G \cap A_t^T|}{|A_t^G \cup A_t^T|} \]
where $A_t^G$ is the ground truth bounding box area and $A_t^T$ is the prediction by the tracking algorithm.

And the average overlap is:
\[ \Phi_{N_S} = \frac{1}{N_S} \sum_{t=1}^{N_S} \phi_t \]

The expected average overlap $\hat{\Phi}_{N_s} = \langle\Phi_{N_s}\rangle$ is evaluated across multiple sequence lengths to produce an EAO curve. The final \textbf{Supervised EAO score} is computed as:

\[
\hat{\Phi} = \frac{1}{N_{hi} - N_{lo} + 1} \sum_{N_s=N_{lo}}^{N_{hi}} \hat{\Phi}_{N_s}
\]

where $[N_{lo}, N_{hi}]$ defines typical short-term tracking durations. EAO is stricter than the average overlap (AO) in penalizing poor performance, as trackers are reset more frequently on challenging sequences, reducing the EAO score. This reset-based computation reduces variance compared to no-reset experiments and better captures short-term tracking capability~\cite{VOT2015, VOT2016}. The reference Python implementation deviates from this definition in one respect: it builds the EAO curve only up to the longest run of the evaluated tracker and averages the score over the part of $[N_{lo}, N_{hi}]$ that this curve reaches, so the zero overlaps required by the definition after a failure are dropped for exactly the trackers that fail most often\footnote{\href{https://github.com/votchallenge/toolkit/issues/151}{\texttt{votchallenge/toolkit\#151}}}. For a single run that fails after 32 frames with an overlap of 0.8, it reports an EAO of 0.80 over the interval $[20, 50]$ where the definition gives 0.70, and it returns no value when the curve ends before $N_{lo}$. Our fork pads the overlaps of every failed run with zeros up to the length of the longest evaluated sequence and builds the curve to that length, so that all trackers are averaged over the same interval.

For our second experiment, which analyzes tracker performance under varying initialization sizes, we use a \textbf{normalized displacement metric} to ensure fair evaluation.
It is defined as follows: for each candidate window $W_t$, we compute the normalized displacement:
$$
m_{bbox} = \frac{d_{total}}{\bar{s}}
$$
where $d_{total} = \sum_{i=t}^{t+L-2} \|\mathbf{c}^{i+1} - \mathbf{c}^i\|$ is the cumulative distance traveled by the object center, $t$ is a starting frame index, $L$ - a subsequence length, $c^i$ is the bounding box center and $\bar{s}$ is the average diagonal size across the window.

This bounding-box-relative movement metric solves a critical evaluation problem: a poor tracker that repeats the initial bounding box position may achieve artificially high IoU scores when object movement is small relative to its size. We define a lazy tracker as one that repeats the initial bounding box position throughout the entire sequence without processing visual details. In a sequence where the distance between a ground truth bounding box center and the starting bounding box center at any moment is less than its minimal side in the absence of a scale change, a lazy tracker will achieve zero failures (a robustness score of 0), as IoU will never reach zero, appearing successful even though it provides no actual tracking capability. Such a lazy tracker provides no functional tracking capability but can appear highly accurate in the metrics. 

By requiring $m_{bbox} \geq \theta$ with $\theta = 1$, we ensure that the object moves at least one average diagonal size during the evaluation window, forcing the trackers to actively adapt to motion rather than passively maintaining the initial estimate. This constraint helps differentiate between efficient tracking algorithms and those that are simply accidental, but it does not guarantee that a sequence is meaningful in the general case, as an object can spin around some point with a small radius and still have a large $d_{total}$.

When natural movement is insufficient ($m_{bbox} < \theta$), we apply temporal sub-sampling by factor $k = \lceil\theta/m_{bbox}\rceil$, extracting every $k$-th frame to achieve the required movement while maintaining $L=50$ frames.

\begin{figure}[h]
\centering
\includegraphics[width=1\linewidth]{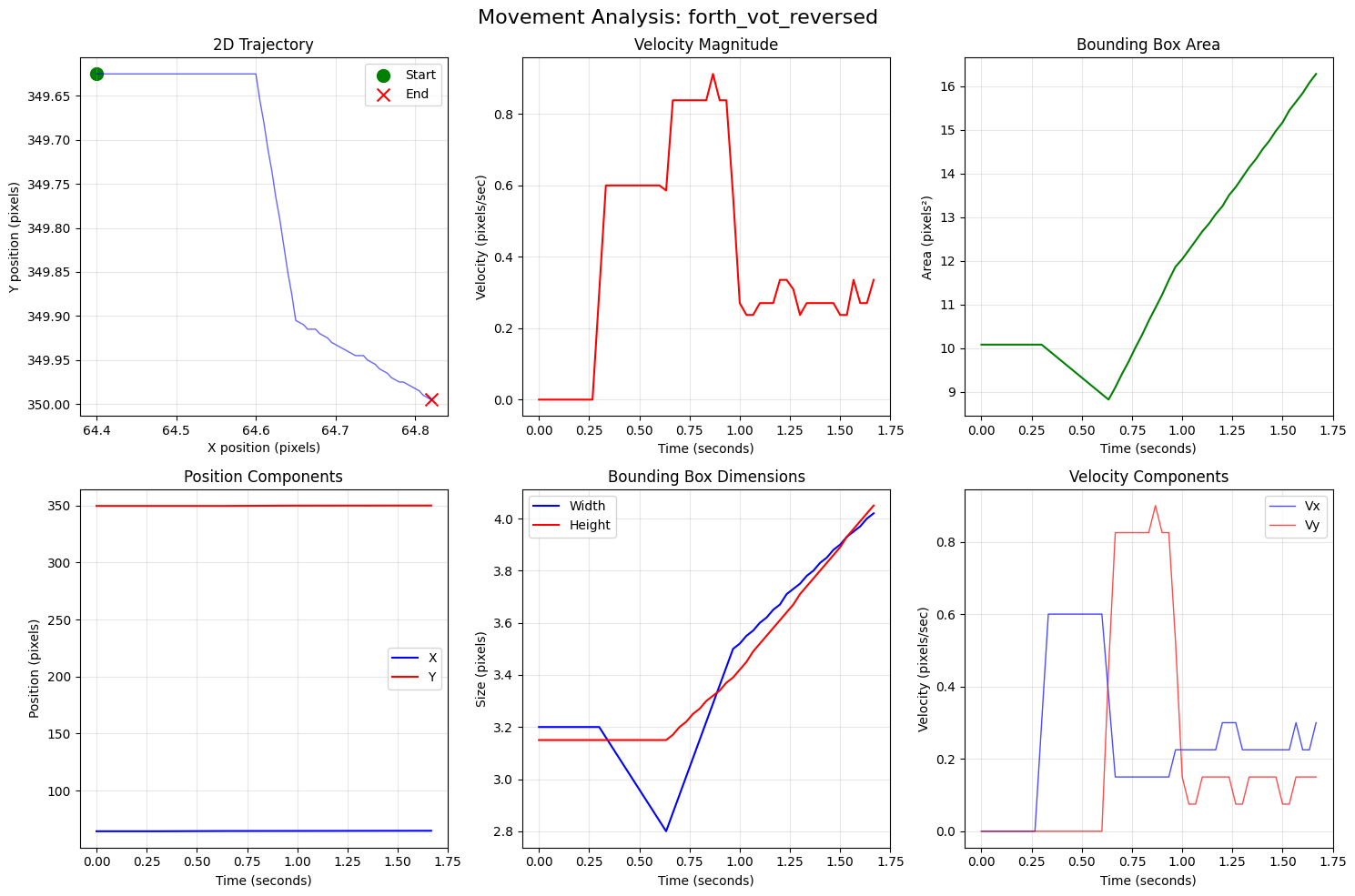}
\caption{Visualization of the movement analysis of \textbf{Video sequence 2}.}
\label{fig:movement_analysis_forth}
\end{figure}

An example of such a sequence might be frames 0-50 of \textbf{Video sequence 2} in \cref{fig:movement_analysis_forth}, where it is clear that the ground-truth bounding box almost does not move. Due to the lack of a confidence parameter in many of the tested trackers, they might be ``initialized''; however, the robustness metric becomes uninterpretable when motion is insufficient, and further comparisons across baseline and temporal sub-sampling experiments would be incorrect.
\section{Tracking Algorithms}
\subsection{Overview}
We evaluate 16 object-tracking algorithms, ranging from simple correlation filters to advanced methods such as Siamese networks and a Transformer. We selected algorithms from 5 categories that were theoretically suitable for real-time performance: Correlation Filter-based, motion-based and color histogram trackers, classical methods such as Boosting and MIL, Siamese networks, and lightweight transformer ViT. The overview with sources and key characteristics can be seen in~\cref{tab:tracker_categories}.

\begin{table*}[t]
\centering
\small
\setlength{\tabcolsep}{6pt}
\caption{Overview of evaluated tracking algorithms categorized by approach and computational characteristics.}
\label{tab:tracker_categories}
\begin{tabular}{@{}%
    >{\RaggedRight\arraybackslash\hyphenpenalty=10000\exhyphenpenalty=10000}p{2.9cm}%
    >{\RaggedRight\arraybackslash\hyphenpenalty=10000\exhyphenpenalty=10000}p{3.6cm}%
    >{\RaggedRight\arraybackslash\hyphenpenalty=10000\exhyphenpenalty=10000}p{6.7cm}@{}}
\toprule
\textbf{Category} & \textbf{Trackers} & \textbf{Key Characteristics} \\
\midrule

\textbf{Correlation Filter-Based}
& MOSSE\textsuperscript{a}~\cite{MOSSE}                             \newline
  KCF\textsuperscript{a}~\cite{henriques2014high, KCF_Orig, KCF_Improvement} \newline
  CSRT\textsuperscript{a}~\cite{CSRT} 
& Fast correlation filters                                      \newline
  CSRT: best accuracy, high computational cost                  \newline
  KCF: lacks scale adaptation \\
\midrule
\textbf{Motion-based and color histogram trackers}
& MedianFlow\textsuperscript{a}~\cite{MedianFlow}                            \newline
  CamShift\textsuperscript{a}~\cite{CamShift}                       \newline
  MeanShift\textsuperscript{a}                                      \newline
  ASMS\textsuperscript{d}~\cite{ASMS}                               \newline 
  TLD\textsuperscript{a}~\cite{TLD}
&  Limited robustness                                                  \newline
  ASMS: Scale-adaptive mean-shift with color histograms               \\ 
\midrule
\textbf{Boosting \& MIL}
& Boosting\textsuperscript{a}~\cite{Boosting}                       \newline
  MIL\textsuperscript{a}~\cite{MIL}
& Online learning approaches \\
\midrule
\textbf{Siamese Networks}
& SiamFC\textsuperscript{c}~\cite{siamfc}                           \newline
  SiamRPN\textsuperscript{c}~\cite{siamrpn}                         \newline
  SiamRPN++\textsuperscript{c}~\cite{siamrpnpp}                     \newline
  DaSiamRPN\textsuperscript{b}~\cite{dasiamrpn}                     \newline
  NanoTrack\textsuperscript{b}~\cite{nanotrack}
& Deep learning trackers                                        \newline 
  SiamFC: strong on small objects, isotropic scaling            \newline
  SiamRPNs: anisotropic scaling via region proposals            \newline
  NanoTrack: best accuracy-efficiency balance  \\
\midrule
\textbf{Lightweight Deep} 
& ViT\textsuperscript{b}~\cite{opencv-zoo-vittrack} 
& Transformer optimized for embedded deployment \\
\bottomrule
\end{tabular}

\vspace{2pt}
{\footnotesize
\begin{tabular}{@{}ll@{}}
\textsuperscript{a}Naive OpenCV CPU implementation~\cite{opencv_library}            &
\textsuperscript{b}OpenCV DNN CUDA backend (FP16 precision)~\cite{opencv_library}   \\
\textsuperscript{c}PyTorch CUDA backend (FP32 precision)                            &
\textsuperscript{d}OpenCV based custom implementation~\cite{ASMS-impl}              \\
\end{tabular}}
\end{table*}

\subsection{Non-default parameters}
Trackers not mentioned in this subsection have default parameters from OpenCV. On the Jetson, we configured all OpenCV DNN-based trackers (DaSiamRPN, NanoTrack, and ViT) to use CUDA as the DNN backend and FP16 precision as the CUDA target for better inference performance.

For the \textbf{CSRT} tracker, we selected an aggressive scale learning rate to allow the algorithm to adapt to rapid scale changes; the number of scales was also adjusted accordingly. We increased the scale step so that the maximum checked size grows to 3.4 in each direction. The detailed parameter listing is available in \cref{tab:csrt_parameters}.

\begin{itemize}
    \item \textbf{SiamFC}: The evaluation employs a minimized adaptation of the PyTorch implementation by~\citet{siamfc-pytorch} with an AlexNetV1 backbone. The tracker utilizes weights (\texttt{siamfc\_alexnet\_e50.pth}) pre-trained for 50 epochs on the GOT-10k dataset.
    \item \textbf{SiamRPN}: The implementation builds on the PyTorch tracker from~\citet{siamrpn-pytorch}. It uses an AlexNet backbone pre-trained on ImageNet and fine-tuned on ILSVRC-VID, YouTube-BB, ImageNet Detection, and COCO.
    \item \textbf{DaSiamRPN}: The setup relies on model files provided by the OpenCV DNN module, which reference the original repository and employ PyTorch models pre-trained on ImageNet.
    \item \textbf{SiamRPN++}: Our re-implementation of PySOT\footnote{\href{https://github.com/STVIR/pysot}{\texttt{github.com/STVIR/pysot}}} with the ResNet-50 model \texttt{siamrpn\_r50\_l234\_dwxcorr}. Unlike PySOT, its smallest box is 1\,pixel instead of 10\,pixels, and it uses PySOT's default tracking parameters instead of the model's own.

    \item \textbf{NanoTrack}: OpenCV version with ONNX models for both the backbone and head network components from the SiamTrackers repository by~\citet{siamtrackers-nanotrack} was used.
    \item \textbf{ViT}: Both the implementation and the pre-trained weights originate from the OpenCV Model Zoo~\cite{opencv_library, opencv-zoo-vittrack}.
\end{itemize}

DaSiamRPN, NanoTrack and SiamRPN keep the smallest box of their implementations: they never report a box narrower or lower than 10\,pixels. SiamFC and ViT have no such limit. On targets with a diagonal below about 12 pixels, the limit makes the boxes of DaSiamRPN, NanoTrack and SiamRPN too large, which lowers their accuracy but not their robustness (\cref{subsec:min_init_size}). The lower limit of our SiamRPN++ gives it an advantage on the smallest targets that its relatives do not have.
\section{Experiments}
\label{sec:experiments}
We conducted five distinct experiments to evaluate the performance of the tracking algorithms under various conditions:

\begin{enumerate}
    \item \textbf{Real-World Baseline} evaluates baseline performance by running the original VOT configuration on two test sequences with multiple repetitions. This experiment establishes general performance characteristics across all evaluated trackers and serves as an assessment in realistic scenarios.

    \item \textbf{Minimum Initialization Size Study} investigates how the initial object size impacts accuracy, robustness, and crash rates of the different algorithms. By varying the initialization size from a diagonal of about 5 to about 27 pixels, we identify each tracker's sensitivity to initial scale and the minimum viable object size for successful tracking in LWIR imagery.

    \item \textbf{Controlled Baseline} compares all trackers on a challenging segment of the sequence. To allow tracking without re-initialization, the trackers are initialized with the common minimum-viable bounding box size identified in Experiment 2.

    \item \textbf{Temporal Sub-sampling} examines the relationship between tracking accuracy and frame-skipping rates to simulate rapid, real-world movement. This experiment uses the minimum feasible bounding box size determined in Experiment 2 to ensure a fair comparison across all trackers.

    \item \textbf{Public Anti-UAV Benchmarks} repeats the supervised evaluation on Anti-UAV300, Anti-UAV410, Anti-UAV600 and CST Anti-UAV (1,147 sequences, 687 of them distinct) and relates track loss to the size and the motion of the target as they occur in these sequences. It tests whether the findings of Experiments 2 and 4 hold beyond our two sequences and without temporal sub-sampling.
\end{enumerate}

All experiments use the supervised mode of the standard VOT short-term protocol~\cite{VOT_TPAMI}, which re-initializes the tracker five frames after each failure. It has no time budget, so accuracy, robustness and EAO do not depend on the speed of the hardware they are computed on. We do not use the real-time mode of the toolkit, which runs the same protocol with a budget of one frame interval per update. Its grace period is documented as a time but counts late updates\footnote{\href{https://github.com/votchallenge/toolkit/issues/153}{\texttt{votchallenge/toolkit\#153}}}, and after an update that exceeds the budget it skips frames only while the remaining delay is longer than one frame interval and then discards the rest. A tracker that never needs more than two frame intervals for a frame is therefore never made to skip one: on our sequences, recorded at 30 FPS, a tracker running at 15 FPS is scored as if it ran at 30. Both have been fixed in the development branch of the toolkit since we reported them, but not yet in a release; the latest, version 0.9.0, behaves as described. We report the speed of the trackers separately (\cref{fig:three_experiments_comparison}).

The baseline screened all 16 algorithms of \cref{tab:tracker_categories}. TLD, CamShift and MeanShift failed to maintain a lock on any sequence, with several hundred failures per run, and were excluded from Experiments 2 through 5; all subsequent results cover the remaining 13 trackers.

\subsection{Real-World Baseline}
\label{subsec:real_world_baseline}
We planned this experiment as a straightforward, demonstrative, and engineering-relevant evaluation; thus, we used the two drone sequences introduced in~\cref{sec:experimental-methodology} without modification. The baseline experiment employed the default VOT configuration, with 15 repetitions for statistical reliability, especially in metrics such as Frames per Second (FPS). The configuration is given in \cref{tab:baseline_experimental_configuration} in the Appendix.

\begin{table}[b]
\centering
\begin{threeparttable}
\caption{Real-World Baseline on the two sequences. Metrics include Accuracy (A), Robustness (R), and Expected Average Overlap (EAO). Trackers are ordered by EAO; the best accuracy and EAO are in bold.}
\label{tab:tracker_performance_comparison}
\begin{tabular}{@{}lccc@{}}
\toprule

\textbf{Tracker} & \textbf{A} & \textbf{R} & \textbf{EAO} \\
\midrule
ViT                 & 0.437          & 0.00              & \textbf{0.560} \\
SiamRPN++           & 0.211          & 0.00              & 0.510 \\
SiamFC              & 0.297          & 0.06\tnote{a}     & 0.505 \\
NanoTrack           & 0.443          & 0.00              & 0.494 \\
MedianFlow          & 0.276          & 3.57              & 0.407 \\
SiamRPN             & 0.376          & 0.86              & 0.395 \\
DaSiamRPN           & 0.381          & 0.00              & 0.388 \\
KCF                 & \textbf{0.472} & 49.86             & 0.186 \\
CSRT                & 0.411          & 28.29\tnote{a}    & 0.184 \\
MOSSE               & 0.418          & 65.14             & 0.133 \\
ASMS                & 0.309          & 20.57             & 0.094 \\
Boosting            & 0.441          & 49.54\tnote{a}    & 0.047 \\
MIL                 & \textbf{0.472} & 47.14\tnote{a}    & 0.045 \\
\midrule
TLD\tnote{b,c}        & 0.000          & 792.86            & --    \\
CamShift\tnote{b,c}   & 0.023          & 755.14            & --    \\
MeanShift\tnote{b,c}  & 0.319          & 634.86            & 0.005 \\
\bottomrule
\end{tabular}
\begin{tablenotes}[flushleft]
\footnotesize
\item[a] Crashes included: 24.86 (CSRT), 45.03 (Boosting) and 44.57 (MIL) per sequence, when (re-)initialized in Video sequence 2 while the drone's diagonal is below 10 pixels. SiamFC crashed once, at the first frame of one of its 15 runs.
\item[b] A dash: too few frames tracked to compute EAO.
\item[c] Three lowest trackers were excluded before the toolkit fixes, as they failed too often. Not directly comparable to other results.
\end{tablenotes}
\end{threeparttable}
\end{table}

FPS was computed from the VOT Toolkit timing logs (\texttt{<dataset>\_<repetition>\_time.value} files), which store the per-frame processing time \(t\) in seconds for each run. For each tracker, we averaged \(t\) across all repetitions of the baseline experiment on \texttt{Video sequence 1} to obtain \(\bar{t}_{\mathrm{ms}}\). Then we converted to frames per second using the identity \( \mathrm{FPS} = \frac{1}{\bar{t}_{\mathrm{sec}}} \). \cref{fig:performance_analysis} in the Appendix includes a plot of the average FPS per tracker for this experiment. Detailed results are shown in~\cref{tab:tracker_performance_comparison}.

ViT, SiamRPN++, NanoTrack and DaSiamRPN were the most robust trackers in this experiment: they did not require a single re-initialization and followed the target to the end of both sequences in every run. The other trackers were re-initialized almost only in Video sequence 2, and there mostly while the drone was small. CSRT, Boosting and MIL crashed 29 to 53 times per run, and every one of their crashes and track losses happened while the diagonal of the drone was below 10 pixels. So did 96\% of the track losses of ASMS, 74\% of those of KCF and 67\% of those of MOSSE. This dependence on the size of the target is what the Minimum Initialization Size Study (\cref{subsec:min_init_size}) examines.

Accuracy and EAO rank the trackers differently. Accuracy counts only the frames in which a tracker follows the target, and every re-initialization starts it again on the ground-truth box, so frequent re-initialization does not lower it: KCF and MIL have the highest accuracy in \cref{tab:tracker_performance_comparison}, although they were re-initialized about 50 times per sequence. EAO counts the frames after a track loss as zero overlap and ranks them near the bottom. Conversely, SiamRPN++ never lost the target but has the lowest accuracy of the 13 retained trackers: 0.81 in Video sequence 1 and 0.11 in Video sequence 2. The accuracy in \cref{tab:tracker_performance_comparison} weights each sequence by its length, so Video sequence 2 makes up 86\% of it.

\subsection{Minimum Initialization Size Study}
\label{subsec:min_init_size}

\begin{figure}[b]
\centering
 \includegraphics[width=1\linewidth]{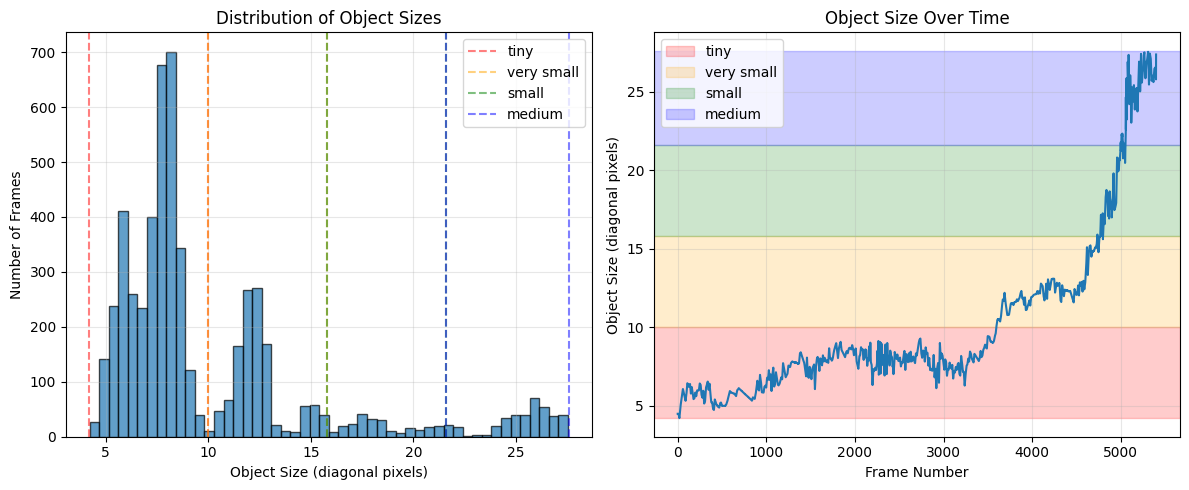}
\caption{Visualization of diagonal size distribution across \textbf{Video sequence 2}.
(a) Distribution of object sizes over all frames; (b) object size over time.
Dashed lines and shaded bands mark the tiny/very-small/small/medium size regimes.}
\label{fig:dataset_distribution_metrics}
\end{figure}

\begin{figure*}[t]
    \centering
    \begin{subfigure}[t]{\textwidth}
        \centering
        \includegraphics[width=\linewidth]{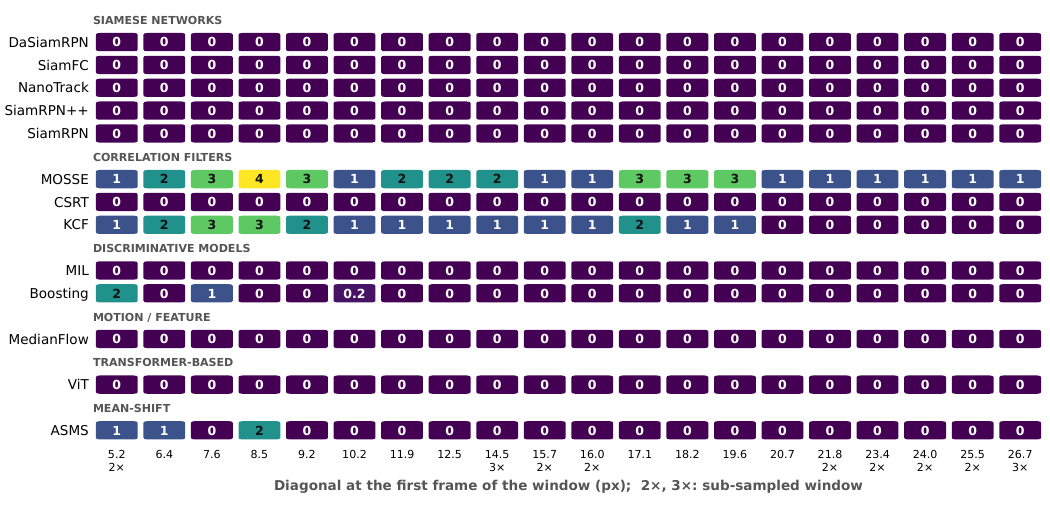}
        \caption{Track-loss failures.}
        \label{fig:robustness_init_size}
    \end{subfigure}
    \par\medskip
    \begin{subfigure}[t]{\textwidth}
        \centering
        \includegraphics[width=\linewidth]{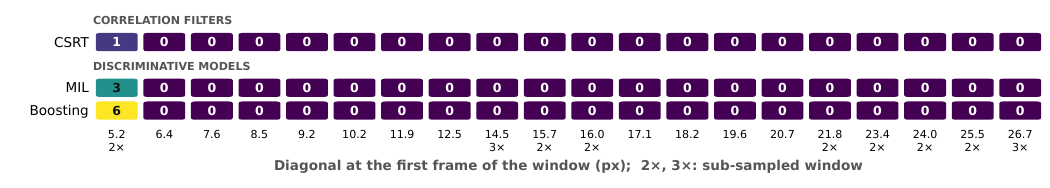}
        \caption{Process crashes.}
        \label{fig:crashes_init_size}
    \end{subfigure}
    \caption{Per-tracker failure counts by target size in the Minimum Initialization Size Study, averaged per sequence (darker is more stable). Columns are ordered by the diagonal of the target in the first frame of the window; 2$\times$ and 3$\times$ mark the sub-sampled windows. (a) Track-loss failures; (b) process-level crashes, of the three trackers that crashed.}
    \label{fig:tracker_failures_by_size}
\end{figure*}

Experiments 2 to 4 use the configuration in \cref{tab:min_size_experimental_configuration}: the protocol of the Real-World Baseline with 10 instead of 15 repetitions.

As already mentioned, subsequence selection for the second experiment required a minimum target displacement equal to one bounding box diagonal. Imposing this threshold provided the necessary discriminative power to isolate correctly predicting trackers from failing ones.

\begin{table}[t]
\centering
\begin{threeparttable}
\caption{Experimental Configuration Parameters}
\label{tab:min_size_experimental_configuration}
\begin{tabular}{@{}lll@{}}
\toprule
\textbf{Parameter} & \textbf{Value} & \textbf{Notes} \\
\midrule
Supervision Mode    & Supervised         & All experiments      \\
Repetitions         & 10\tnote{a}        & Per sequence         \\
Skip Initialize     & 5 frames\tnote{b}  & After failure        \\
AR Sensitivity      & 30                 & Default VOT          \\
\midrule
\multirow{3}{*}{EAO Score Range\tnote{c}}
& 20--50    & Size-based experiment~\ref{subsec:min_init_size}           \\
& 20--847   & Controlled Baseline~\ref{subsec:controlled_baseline}    \\
& 20--847   & Speedup experiments~\ref{subsec:temporal_sub_sampling}  \\
\midrule
Evaluation Metrics & \multicolumn{2}{l}{EAO, Average accuracy, Robustness} \\
\bottomrule
\end{tabular}
\begin{tablenotes}[flushleft]
\footnotesize
\item[a] The toolkit stops after three runs if they give identical trajectories; only Boosting and MIL can vary between runs
\item[b] Number of frames skipped after tracking failure (IoU between ground truth and predicted bounding box = 0)
\item[c] [N\textsubscript{lo}, N\textsubscript{hi}] defines sequence length range for EAO calculation, varying by experiment type to match evaluated sequence characteristics, as mentioned in~\cref{sec:experimental-methodology}
\end{tablenotes}
\end{threeparttable}
\end{table}

The \textbf{Video sequence 2} (5,400 frames) was divided into 20 equal-percentage sub-ranges based on the bounding box diagonal size for this experiment. Each sub-range holds about 270 frames (5\%) of the sequence, whose diagonals range from 4.2 to 27.5 pixels. From each sub-range we take one window of 50 frames, chosen as described below; the windows start at diagonals of 5.2 to 26.7 pixels, from a target of about $4 \times 4$ pixels to one of about $22 \times 15$ pixels (\cref{fig:size_eao} in the Appendix).

Distribution of object sizes and size progression over time of the Video sequence 2 is displayed in~\cref{fig:dataset_distribution_metrics}.

Such a sequence suits well for testing scale change and initialization of trackers with small sizes. The main criteria for selecting a slice for a specific initial size range were the amount of movement a drone made, normalized by its size. Nine of the 20 windows had to be sub-sampled, by a factor of 2 or 3, which may have affected their difficulty. However, this remained fair, as every tracker was evaluated on the same windows.

The \textbf{Video sequence 1} (900 frames) was divided into 10 equal percentage sub-ranges; the KCF tracker failed only once on it, while all other trackers never did. Therefore, this sequence will not be discussed in this experiment. 

For each of the 20 sub-ranges, we selected the 50-frame window with the largest normalized displacement exceeding 1; if no window reached 1, we sub-sampled the most fitting one, so that its 50 frames span about 100 or 150 frames of the sequence.

Three observations set the minimum initialization size. CSRT, MIL and Boosting crash when started on very small targets: in the Real-World Baseline, all their crashes happened while the diagonal of the drone was below 10 pixels (\cref{subsec:real_world_baseline}). DaSiamRPN, NanoTrack and SiamRPN never report a box smaller than $10 \times 10$ pixels, which limits their overlap with an $8 \times 6$ pixel target (10-pixel diagonal) to 0.48 and with a $10 \times 7$ pixel target (12-pixel diagonal) to 0.70. Their EAO accordingly rises from 0.52--0.54 in the window that starts at 10.2 pixels to 0.70--0.74 in the one at 11.9 pixels, where every tracker except MOSSE, KCF and ASMS reaches at least 0.67 (\cref{fig:size_eao} in the Appendix). On the public benchmarks, the Siamese trackers lose slowly moving targets of 12 pixels and more about ten times less often than targets of 6 to 12 pixels (\cref{subsec:public_benchmarks}). We therefore start all trackers at a 12-pixel diagonal in the subsequent experiments, the smallest size at which every tracker can start and report a box that fits the target.

The results indicate that deep learning-based trackers are more robust than KCF, MOSSE, ASMS and Boosting when the initial object is tiny (\cref{fig:robustness_init_size}), but not in EAO: in the windows of 6.4 to 9.2 pixels, CSRT, MIL, Boosting and MedianFlow reach 0.47 to 0.85, and DaSiamRPN, NanoTrack, SiamRPN and ViT only 0.26 to 0.50.

\subsection{Controlled Baseline}
\label{subsec:controlled_baseline}

\begin{figure}[!t]
\centering
\captionof{table}{Controlled Baseline (Experiment 3): trackers started at a 12-pixel diagonal, supervised mode, 10 repetitions, EAO over sequence lengths of 20 to 847 frames. R is the length-weighted mean number of re-initializations per sequence. Trackers are ordered by EAO; the best accuracy and EAO are in bold.}
\label{tab:exp3_tracker_performance}
\begin{tabular}{@{}lccc@{}}
\toprule
\textbf{Tracker} & \textbf{A} & \textbf{R} & \textbf{EAO} \\
\midrule
SiamRPN++   & \textbf{0.776} & 0.00  & \textbf{0.796} \\
NanoTrack   & 0.739          & 0.00  & 0.732 \\
SiamRPN     & 0.717          & 0.00  & 0.726 \\
SiamFC      & 0.530          & 0.00  & 0.719 \\
CSRT        & 0.594          & 0.00  & 0.704 \\
Boosting    & 0.514          & 0.00  & 0.693 \\
ViT         & 0.677          & 0.00  & 0.664 \\
DaSiamRPN   & 0.599          & 0.00  & 0.610 \\
MIL         & 0.495          & 0.00  & 0.608 \\
MedianFlow  & 0.546          & 0.34  & 0.510 \\
ASMS        & 0.369          & 0.66  & 0.323 \\
KCF         & 0.580          & 8.21  & 0.249 \\
MOSSE       & 0.373          & 15.83 & 0.104 \\
\bottomrule
\end{tabular}
\vspace{10pt}
\includegraphics[width=\linewidth]{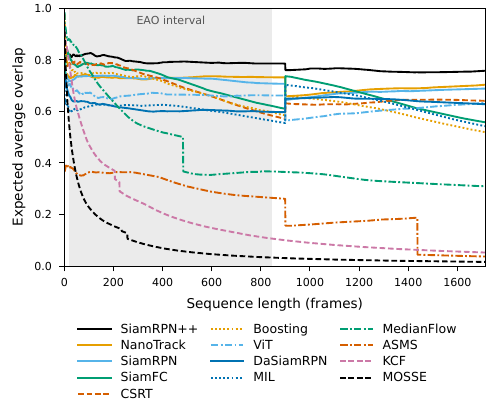}
\captionof{figure}{EAO curves of the Controlled Baseline: the expected average overlap over the first $N_s$ frames of a run, for every sequence length $N_s$. The EAO score in \cref{tab:exp3_tracker_performance} is the mean over the shaded interval of 20 to 847 frames. The steps at 900 frames are where the runs on Video sequence 1 end.}
\label{fig:exp2_vot_plots}
\end{figure}

\begin{figure}[!t]
\centering
\includegraphics[width=0.85\linewidth]{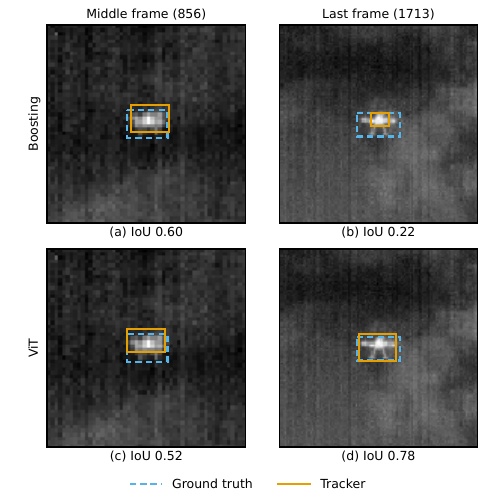}
\caption{Tracking behavior in the Controlled Baseline on the middle and the last frame of Video sequence 2 (first run of each tracker; crops of 52 and 110 pixels around the target). (a--b) Boosting fits the drone in the middle of the sequence but keeps its box small as the drone grows; (c--d) ViT follows the growth.}
\label{fig:tracking_comparison}
\end{figure}

Experiment 2 demonstrated that a minimum bounding box diagonal size of 12 pixels is necessary for a fair comparison. 
Started at this size, every tracker except MedianFlow, ASMS, KCF and MOSSE follows both sequences without a single re-initialization (\cref{tab:exp3_tracker_performance}), so accuracy and EAO separate them. SiamRPN++ leads on both, with an EAO of 0.796 and an accuracy of 0.776, followed in EAO by NanoTrack, SiamRPN and SiamFC. Boosting reaches an EAO of 0.693, above ViT and DaSiamRPN, but an accuracy of only 0.514. EAO is computed from the first 20 to 847 frames of a run and weighs the early frames most, whereas accuracy covers every frame, so a large gap between the two marks a tracker that is precise at first and loses precision later, here as the target grows (\cref{fig:exp2_vot_plots}). The gap is about 0.18 for Boosting and SiamFC and about 0.11 for MIL and CSRT, while DaSiamRPN, NanoTrack, SiamRPN, SiamRPN++ and ViT stay within 0.02, consistent with an inability of the former to adapt to scale changes (\cref{fig:tracking_comparison}).

The outcome may be due to MIL and Boosting being classifiers that learn to distinguish between an object and its immediate background. Our sequences, which featured a single drone in a clear sky (constant background) with no occlusions, provided an ideal scenario for these classifiers (high contrast), with sensor noise as the only distractor.

\subsection{Temporal Sub-sampling}
\label{subsec:temporal_sub_sampling}
For Video sequence 2, we selected the longest continuous subsequence until the end of the sequence, ensuring that the drone’s diagonal is always at least 12 pixels. For Video sequence 1, we used the entire sequence as the target, as the target size exceeded our criteria throughout the sequence.  This experiment resulted in an unexpected outcome: rapid movement turned out to be a significant issue. At speed-up factors of 12 to 14, even DaSiamRPN, NanoTrack and SiamRPN began to lose the target on the easy part of the more complex sequence (\textbf{Video sequence 2}), so they are not entirely reliable for tracking an object from start to end in real-world conditions. The average FPS is shown in \cref{fig:performance_analysis_speed_up}. 

\begin{figure}[t]
    \centering
    \includegraphics[width=\linewidth]{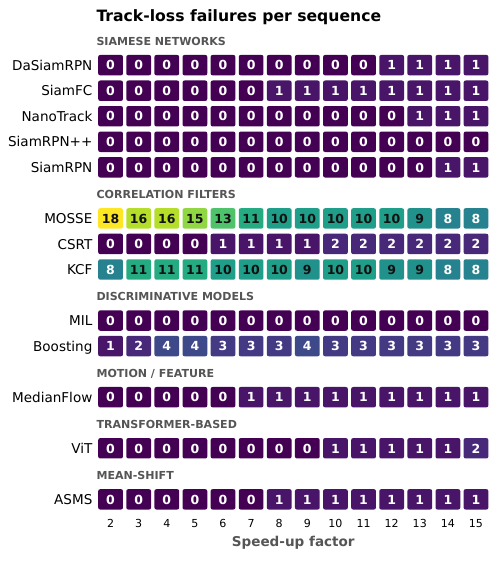}
    \caption{Track-loss failures on Video sequence 2 as a function of the speed-up factor, mean per run (darker is more stable). A higher factor shortens the sequence, from 856 frames at 2$\times$ to 114 at 15$\times$, so the counts of trackers that fail throughout fall although their failures per frame rise: MOSSE fails 18 times at 2$\times$ and 8 times at 15$\times$, 21 and 70 times per 1000 frames.}
    \label{fig:robustness_speedup}
\end{figure}

This experiment showed that most of the compared algorithms cannot handle sequences with significant frame-to-frame leaps (\cref{fig:robustness_speedup}). On Video sequence 2, MOSSE, KCF and Boosting lost the target from a speed-up factor of 2, CSRT from 6, MedianFlow from 7, and ASMS from 8. Among the deep-learning trackers, SiamFC failed from a factor of 8 and ViT from 10, whereas DaSiamRPN, NanoTrack and SiamRPN held the target up to factors of 11, 12 and 13, respectively. Only SiamRPN++ and MIL showed no track loss up to the highest factor tested, 15. The failures of the Siamese trackers all occurred in one segment of Video sequence 2, where the medium-sized drone hardly changed scale but moved rapidly across about a quarter of the field of view, so their order rests on this single segment. On Video sequence 1, only KCF and MOSSE lost the target from a factor of 2, Boosting from 7, CSRT from 10 and DaSiamRPN from 12; the other trackers held it up to 15.

\subsection{Public Anti-UAV Benchmarks} \label{subsec:public_benchmarks}

Our two sequences give controlled conditions but little variety. This experiment was added after Experiments 1 through 4 were completed, once the public benchmarks could be downloaded. To test whether the findings of Experiments 2 and 4 hold on independent data, we ran the 13 trackers of Experiments 2 through 4 on four public thermal drone-tracking benchmarks: the infrared videos of Anti-UAV300~\cite{anti_uav_original}, Anti-UAV410~\cite{anti_uav410}, Anti-UAV600~\cite{anti_uav600} and CST Anti-UAV~\cite{xie2025cst}. We used all 318, 410 and 220 sequences of Anti-UAV300, Anti-UAV410 and CST Anti-UAV, and the 199 sequences of the training and validation splits of Anti-UAV600 that come with annotations. Together these are 1,147 sequences with 1.21 million frames. The median target diagonal is 57, 47, 35 and 15 pixels, respectively.

As in the Real-World Baseline, we used the supervised mode of the VOT short-term protocol~\cite{VOT_TPAMI}, with one repetition per tracker and sequence, and the same tracker parameters and weights as in the other experiments. A tracker is never re-initialized on a frame in which the drone is not in view. Unlike all other experiments, these runs were made on a compute cluster and not on the Jetson board: the OpenCV-based trackers~\cite{opencv_library}, including DaSiamRPN, NanoTrack and ViT, ran on the CPU with FP32 precision, and the three PyTorch trackers on NVIDIA TITAN X (Pascal) and TITAN Xp GPUs. The supervised mode has no time budget, so accuracy and robustness do not depend on the processing speed, but we report no speed for this experiment.

A benchmark sequence does not sweep one variable as the sequences of Experiments 2 and 4 do. We therefore attribute every track loss to the state of the target in the frame in which it happened, taken from the ground truth: its \emph{size}, the diagonal of the bounding box, and its \emph{motion}, the largest shift of the box center between two consecutive frames within the last five frames, as a fraction of the diagonal. For each size or motion class we divide the number of track losses by the number of frames in which the tracker was evaluated on a target in that class, and report failures per 1000 evaluated frames, so that rare and common classes can be compared. A tracker counts as unable to start at a size if at least 90\% of its start attempts there crash.

\begin{figure*}[t]
    \centering
    \includegraphics[width=\linewidth]{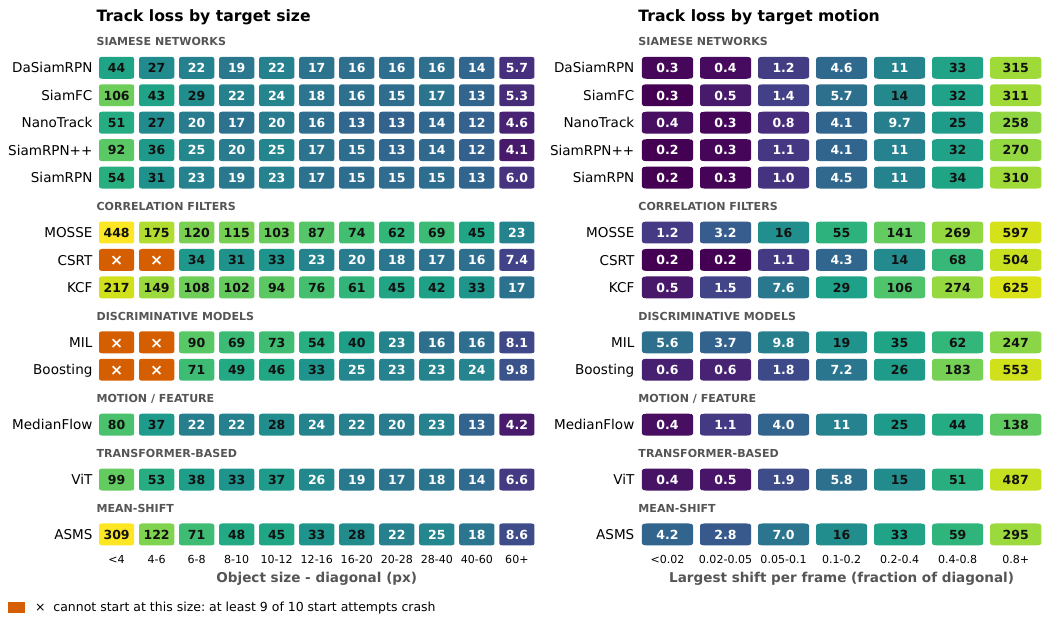}
    \caption{Track loss on Anti-UAV300, Anti-UAV410, Anti-UAV600 and CST Anti-UAV (1,147 sequences, 687 of them distinct), in failures per 1000 evaluated frames (darker is more stable): by target size (left) and by target motion (right). $\times$ marks sizes at which a tracker cannot be initialized.}
    \label{fig:public_failures}
\end{figure*}

\textbf{Motion.} Track loss grows with target motion for every tracker (\cref{fig:public_failures}, right). While the target moves less than 0.05 diagonals per frame, the five Siamese trackers lose it 0.2 to 0.5 times per 1000 frames. Between 0.4 and 0.8 diagonals they lose it 25 to 34 times, and above 0.8 diagonals 258 to 315 times. KCF and MOSSE degrade much earlier, with 29 and 55 losses per 1000 frames at 0.1 to 0.2 diagonals and 106 and 141 at 0.2 to 0.4 diagonals. CSRT stays close to the Siamese trackers up to 0.4 diagonals (14 losses) and then rises to 68 and 504. This is the order in which the tracker families fail in \cref{fig:robustness_speedup}, obtained here without temporal sub-sampling. In Video sequence 2, the largest shift between consecutive frames is 0.07 diagonals at the original frame rate, 0.50 at a sub-sampling factor of 7 and 0.88 at a factor of 12, so shifts above 0.8 diagonals first occur at about the factors at which DaSiamRPN, NanoTrack and SiamRPN began to fail in \cref{subsec:temporal_sub_sampling} (12 to 14); SiamFC and ViT already failed from factors of 8 and 10.

\textbf{Size.} CSRT, MIL and Boosting cannot be initialized on targets with a diagonal below 6 pixels: 92\% to 100\% of their start attempts crash there (\cref{fig:public_crashes}), in line with the crashes at the smallest sizes in \cref{fig:crashes_init_size}. For the other trackers, track loss falls steadily with target size, for NanoTrack from 51 losses per 1000 frames below 4 pixels to 16 at 12 to 16 pixels and 4.6 above 60 pixels (\cref{fig:public_failures}, left). Small targets also move further in units of their own size, so \cref{fig:public_size_motion} shows size and motion together. For slowly moving targets (below 0.02 diagonals per frame), the Siamese trackers lose targets below 6 pixels 5.8 times per 1000 frames, targets of 6 to 12 pixels 1.0 to 1.4 times, and targets of 12 pixels and more 0.1 times, which is consistent with the 12-pixel threshold of Experiment 2. At 0.1 diagonals per frame and above, track loss is governed by motion and no longer shows this step.

\textbf{Overall measures.} \Cref{tab:public_ar_eao} lists accuracy, robustness and EAO~\cite{VOT2015} per dataset. NanoTrack and SiamRPN++ have the highest EAO on all four datasets, and KCF and MOSSE are among the last three on each, which agrees with the ranking of the tracker families on our own sequences. Two of our results do not carry over: ViT, first in EAO in the Real-World Baseline, ranks eighth by mean EAO, and MIL, which never lost the target on the sub-sampled Video sequence 2 (\cref{fig:robustness_speedup}), loses it more often than every Siamese tracker in each motion class below 0.8 diagonals per frame (\cref{fig:public_failures}). Neither do the absolute numbers: even the best tracker is re-initialized 7.8 times per sequence on Anti-UAV300 and 19.5 times on CST Anti-UAV, whereas NanoTrack and DaSiamRPN needed no re-initialization on our two sequences. The public sequences contain camera motion, cluttered backgrounds, occlusions and targets that leave the view, which our sequences do not. The best EAO falls from 0.182 on Anti-UAV300 to 0.076 on CST Anti-UAV, as the targets become smaller.

\textbf{Caveats.} (i) The runs were not made on the embedded board, so this experiment says nothing about speed or real-time behavior, and the OpenCV DNN trackers ran with FP32 instead of FP16 precision. (ii) Each tracker was run once per sequence, and TLD, CamShift and MeanShift were not run. (iii) The four benchmarks share material: Anti-UAV410 contains 310 of the 318 Anti-UAV300 sequences, and 150 of the 199 Anti-UAV600 sequences are part of Anti-UAV410, so the 1,147 sequences are 687 distinct ones. Counting each distinct sequence once changes the rates only slightly (220 to 291 instead of 258 to 315 losses per 1000 frames for the Siamese trackers above 0.8 diagonals) and none of the conclusions. (iv) Size and motion are taken from the ground truth and describe the apparent motion in the image, which includes camera motion. (v) Track losses in frames where the target is not in view (4\% of all losses, 8\% on CST Anti-UAV) are counted in \cref{tab:public_ar_eao} but left out of \cref{fig:public_failures}, because they cannot be attributed to a size or a motion. (vi) The classes are unevenly filled: targets below 6 pixels come almost only from Anti-UAV600 and CST Anti-UAV, and less than 3\% of the evaluated frames show motion above 0.8 diagonals. (vii) \Cref{fig:public_failures} gives rates per 1000 frames and the size of the target at the moment of the loss, whereas \cref{fig:tracker_failures_by_size} and \cref{fig:robustness_speedup} give counts per sequence and the size at initialization, so the figures can be compared in their pattern but not in their numbers.

\section{Discussion}
\subsection{The Evolution of Siamese Trackers}
To fully understand the performance hierarchy observed in our experiments, it is crucial to consider the development timeline of the Siamese networks. This family of trackers has progressed from a simple matching algorithm to a sophisticated one-shot detection paradigm, with each iteration addressing key limitations of its predecessors.

\textbf{SiamFC} was a novel tracking approach that treated object tracking as a similarity matching problem within a fully convolutional network. Its core idea was to learn a general feature embedding to compare a target template with a search region, using a cross-correlation layer to generate a response heatmap. However, its simplicity was also its primary limitation. The absence of a bounding box regression mechanism required a multi-scale search strategy, which was computationally intensive and less precise. Furthermore, its static, offline-only nature made it vulnerable to significant appearance changes.

\textbf{SiamRPN} represented a fundamental paradigm shift by reformulating the tracking task as \textit{one-shot detection}. This was achieved by integrating a Region Proposal Network (RPN) into the Siamese architecture. The RPN introduced two parallel branches: a \textbf{classification branch} to distinguish the foreground target from the background, and a \textbf{regression branch} to refine the bounding box's position and dimensions. This innovation eliminated the need for SiamFC's multi-scale testing, allowing the framework to leverage large-scale object detection datasets for training. During inference, the template kernel was pre-computed from the first frame, enabling high-speed tracking. However, the introduction of the heavy RPN module led to a significant imbalance in parameter count between it and the feature-extraction backbone, complicating training.

Subsequent research focused on overcoming the new challenges of robustness and architectural limitations. \textbf{DaSiamRPN} addressed the critical issue of tracker distraction in cluttered environments by introducing a \textit{distractor-aware offline training} strategy. By training on semantic negative pairs, it learned a more discriminative model that suppresses distractors without requiring risky online updates. \textbf{SiamRPN++} targeted the performance limitations imposed by shallow network backbones. It introduced a spatial-aware sampling strategy that enabled the use of deep networks, such as ResNet, by overcoming the issue of \textit{strict translation invariance}, which results in substantial bias towards the center, as deep architectures require padding. Furthermore, its use of layer-wise feature aggregation allowed it to fuse semantic information from multiple network levels, unlocking significant performance gains.

\subsection{Synthesis of Findings}
NanoTrack, DaSiamRPN, SiamRPN++ and ViT follow both baseline sequences without a re-initialization, although SiamRPN++ reaches an accuracy of only 0.11 on Video sequence~2 in the Real-World Baseline. The development described in the previous subsection does not predict their order, however: SiamFC, the oldest, has a higher EAO in the Real-World Baseline than SiamRPN, DaSiamRPN and NanoTrack (\cref{tab:tracker_performance_comparison}).

The deep learning trackers rarely lose a tiny target after initialization, although their boxes fit it less well (\cref{subsec:min_init_size}). For DaSiamRPN, NanoTrack and SiamRPN, part of this robustness comes from their 10-pixel box limit, since an oversized box loses a tiny target less easily: on the public benchmarks, they lose targets below 4~pixels about half as often as SiamFC and SiamRPN++, which have no such limit (\cref{fig:public_failures}). That SiamFC and SiamRPN++ also kept the tiny targets of our windows suggests that features learned offline on large RGB datasets carry over to tiny thermal targets without fine-tuning.

The temporal sub-sampling experiment and the public benchmarks, which contain large displacements without sub-sampling (\cref{fig:public_failures}), agree that rapid motion remains an open problem for every tracker we evaluated: above 0.8 diagonals per frame, even the most robust of them loses the target more than 130 times per 1000 frames. On the public benchmarks, these displacements include the motion of the camera; a moving platform adds vibration and oscillation, even on a gimbal, which we did not measure. Such motion makes the target jump between frames and can take it out of view. For a distant target, whose apparent motion is dominated by the vibration of the platform, a linear motion model may not predict these jumps. A close target can leave the field of view, so the tracker needs re-detection to reacquire it when it returns.

The speeds reflect the implementations: the deep learning trackers ran on optimized CUDA backends, the correlation filters on the CPU, and a GPU implementation of algorithms such as CSRT could be considerably faster. NanoTrack, which lost the target in neither baseline, ran at 52~FPS in the Real-World Baseline at 15\,W and at 65~FPS in the Controlled Baseline at 25\,W (\cref{fig:performance_analysis,fig:performance_analysis_controlled_baseline}), above the 60~FPS of \cref{tab:requirements}. The two measurements differ in their sequences as well as in the power mode, and several trackers, among them SiamRPN++, which also lost the target in neither baseline, ran slower in the second, so they do not isolate the effect of the power mode. For trackers that fail often, the frames skipped after each failure also count towards their speed.

\subsection{Limitations}
The controlled experiments of this work rest on \textbf{only two sequences} totaling 6,300 frames, because we could not download any public thermal drone tracking data when they were run. Experiment 5 (\cref{subsec:public_benchmarks}) extends the evaluation to 1,147 public sequences and is consistent with both main findings, but it is weaker evidence than its size suggests: those runs were not made on the embedded board, use a single repetition, cover 13 of the 16 trackers, and the four benchmarks overlap, so that only 687 of the sequences are distinct. Simply speeding up sequences does not directly correspond to actual high-speed performance. Sped-up sequences lack motion blur from rapid relative motion, platform vibrations that would induce rapid field-of-view shifts, and aerodynamic disturbances. Experiment 5 removes the sub-sampling: the displacements in the public sequences are those of the recorded video, and track loss depends on them in the same way. It does not remove the other gaps, because these benchmarks were recorded from the ground, so a fast approach towards the camera and the vibration of a moving platform remain untested. \textbf{Limited environmental diversity} of our own sequences results from capturing them in a single recording location in under an hour. Therefore, the impact of humidity, atmospheric conditions, bright sunlight, or time of day on tracking performance is unclear. We used \textbf{only a single drone model} for both of our sequences; this limits the generalizability of controlled experiments. For example, fixed-wing drones exhibit distinct thermal signatures, aspect ratios, and flight dynamics. Additionally, we evaluated only single-target tracking scenarios. In contrast, operational tracking systems must handle multi-target environments or be initialized with multiple objects and then decide on the priority target.

We conducted Experiments 1 through 4 on an NVIDIA Jetson Orin NX 16GB, which limits generalizability to other embedded platforms with different compute characteristics (Intel Movidius, older Jetson models, or Google Coral Edge TPU). \textbf{Significantly inconsistent computing backends} affect the performance comparability of out-of-the-box correlation filters that utilize naive CPU implementations. At the same time, Siamese networks employ optimized CUDA backends (FP32 for PyTorch and FP16 for OpenCV DNN). Optimized CUDA versions of CSRT or KCF could significantly alter conclusions about the trade-off between correlation filters and deep learning.

LWIR-specific modalities may further alter tracking performance in real-world scenarios; however, we have not investigated the impact of movement and operating temperature on the LWIR camera.

\section{Conclusion and Future Work}
Tracking drones in LWIR video on an embedded board requires a tracker that keeps a target of a few pixels through rapid motion at the frame rate of the camera. Among the 16 trackers we evaluated, the correlation filters KCF and MOSSE, although fast, were re-initialized about 50 and 65 times per sequence, and CSRT, MIL and Boosting could not be started on drones with a diagonal below 6 pixels. At the original frame rate, the deep learning trackers lost the target at most once on our sequences. For the evaluated implementations, a 12-pixel diagonal is the smallest size at which every tracker can start and report a box that fits the target. On the NVIDIA Jetson Orin NX at 25\,W, NanoTrack was the only tracker that lost the target in neither baseline and ran above 60 FPS; of the deep learning trackers, only SiamRPN++ kept the target up to a speed-up factor of 15, but at 45 FPS.

For the trackers we evaluated, rapid motion remains the main open problem. Under temporal sub-sampling, every deep learning tracker except SiamRPN++ began to lose the target at a speed-up factor between 8 and 14. On four public anti-UAV benchmarks, without sub-sampling, the Siamese trackers lost the target about ten times as often when it moved more than 0.8 of its diagonal between frames as when it moved 0.4 to 0.8. The public benchmarks were recorded from the ground, so platform vibration remains untested, and our own sequences show a single drone model at one site.

Future work should address four questions. First, motion blur, which is absent from sub-sampled sequences, affects tracking results and is among the sequence attributes of VOT-TIR~\cite{vot_tir2015}; its effect on modern trackers, and how it differs between visible and LWIR cameras, should be studied. Second, trackers need re-detection for targets that leave the view or jump too far between frames. Third, none of the trackers was adapted to thermal data, yet the Siamese trackers, which lost the target at most once on our sequences at the original frame rate, were re-initialized 8 to 24 times per sequence on the public benchmarks; and CSRT used HOG features, although the choice of features matters for thermal images~\cite{hog_thermal}. Fourth, an ablation of FP16 against FP32 precision should show whether quantization affects targets as small as $3 \times 3$ pixels. Our fork of the VOT toolkit, OpenVOT toolkit, is publicly available for such evaluations.

{
    \small
    \bibliographystyle{ieeenat_fullname}
    \bibliography{main}

@String(CVPR= {IEEE Conf. Comput. Vis. Pattern Recog.})

@String(ICCV= {Int. Conf. Comput. Vis.})

@String(ECCV= {Eur. Conf. Comput. Vis.})

@String(BMVC= {Brit. Mach. Vis. Conf.})

@String(ICASSP=	{ICASSP})

@String(AAAI = {AAAI})

@String(CVPR  = {CVPR})

@String(ICCV  = {ICCV})

@String(ECCV  = {ECCV})

@String(BMVC  =	{BMVC})

@article {VOT_TPAMI,
    author = {Matej Kristan and Jiri Matas and Ale\v{s} Leonardis and Tomas Vojir and Roman Pflugfelder and Gustavo Fernandez and Georg Nebehay and Fatih Porikli and Luka \v{C}ehovin},
    journal={IEEE Transactions on Pattern Analysis and Machine Intelligence},
    title={{A Novel Performance Evaluation Methodology for Single-Target Trackers}},
    year={2016}, month={Nov}, volume={38}, number={11}, pages={2137-2155},
    doi={10.1109/TPAMI.2016.2516982}, ISSN={0162-8828}
}

@misc{boris_sekachev_2020_4009388,
  author       = {Boris Sekachev and
                  Nikita Manovich and
                  Maxim Zhiltsov and
                  Andrey Zhavoronkov and
                  Dmitry Kalinin and
                  Ben Hoff and
                  TOsmanov and
                  Dmitry Kruchinin and
                  Artyom Zankevich and
                  Dmitriy Sidnev and
                  Maksim Markelov and
                  Johannes222 and
                  Mathis Chenuet and
                  a-andre and
                  telenachos and
                  Aleksandr Melnikov and
                  Jijoong Kim and
                  Liron Ilouz and
                  Nikita Glazov and
                  Priya4607 and
                  Rush Tehrani and
                  Seungwon Jeong and
                  Vladimir Skubriev and
                  Sebastian Yonekura and
                  vugia truong and
                  zliang7 and
                  lizhming and
                  Tritin Truong},
  title        = {opencv/cvat: v1.1.0},
  month        = aug,
  year         = 2020,
  publisher    = {Zenodo},
  version      = {v1.1.0},
  doi          = {10.5281/zenodo.4009388},
  url          = {https://doi.org/10.5281/zenodo.4009388},
}

@article{opencv_library,
    author = {Bradski, G.},
    journal = {Dr. Dobb's Journal of Software Tools},
    title = {{The OpenCV Library}},
    year = {2000}
}

@INPROCEEDINGS{MOSSE,
  author={Bolme, David S. and Beveridge, J. Ross and Draper, Bruce A. and Lui, Yui Man},
  booktitle={2010 IEEE Computer Society Conference on Computer Vision and Pattern Recognition}, 
  title={{Visual object tracking using adaptive correlation filters}}, 
  year={2010},
  volume={},
  number={},
  pages={2544-2550},
  doi={10.1109/CVPR.2010.5539960}
}

@ARTICLE{TLD,
  author={Kalal, Zdenek and Mikolajczyk, Krystian and Matas, Jiri},
  journal={IEEE Transactions on Pattern Analysis and Machine Intelligence}, 
  title={{Tracking-Learning- Detection}}, 
  year={2012},
  volume={34},
  number={7},
  pages={1409-1422},
  doi={10.1109/TPAMI.2011.239}
}

@inproceedings{Boosting,
author = {Grabner, Helmut and Grabner, Michael and Bischof, Horst},
year = {2006},
month = {01},
pages = {47-56},
title = {{Real-Time Tracking via On-line Boosting}},
booktitle = {{Proceedings of the British Machine Vision Conference (BMVC)}},
volume = {1},
journal = {Proceedings of British Machine Vision Conference (BMVC)},
doi = {10.5244/C.20.6}
}

@InProceedings{CSRT,
author = {Lukezic, Alan and Vojir, Tomas and Cehovin Zajc, Luka and Matas, Jiri and Kristan, Matej},
title = {{Discriminative Correlation Filter With Channel and Spatial Reliability}},
booktitle = {Proceedings of the IEEE Conference on Computer Vision and Pattern Recognition (CVPR)},
month = {July},
year = {2017}
}

@INPROCEEDINGS{CamShift,
  author={Bradski, G.R.},
  booktitle={Proceedings Fourth IEEE Workshop on Applications of Computer Vision. WACV'98 (Cat. No.98EX201)}, 
  title={{Real time face and object tracking as a component of a perceptual user interface}}, 
  year={1998},
  volume={},
  number={},
  pages={214-219},
  doi={10.1109/ACV.1998.732882}}

@INPROCEEDINGS{MIL,
  author={Babenko, Boris and Yang, Ming-Hsuan and Belongie, Serge},
  booktitle={2009 IEEE Conference on Computer Vision and Pattern Recognition}, 
  title={{Visual tracking with online Multiple Instance Learning}}, 
  year={2009},
  volume={},
  number={},
  pages={983-990},
  doi={10.1109/CVPR.2009.5206737}}

@InProceedings{KCF_Improvement,
author = {Danelljan, Martin and Shahbaz Khan, Fahad and Felsberg, Michael and van de Weijer, Joost},
title = {{Adaptive Color Attributes for Real-Time Visual Tracking}},
booktitle = {Proceedings of the IEEE Conference on Computer Vision and Pattern Recognition (CVPR)},
month = {June},
year = {2014}
}

@InProceedings{KCF_Orig,
author="Henriques, Jo{\~a}o F.
and Caseiro, Rui
and Martins, Pedro
and Batista, Jorge",
editor="Fitzgibbon, Andrew
and Lazebnik, Svetlana
and Perona, Pietro
and Sato, Yoichi
and Schmid, Cordelia",
title={{Exploiting the Circulant Structure of Tracking-by-Detection with Kernels}},
booktitle="Computer Vision -- ECCV 2012",
year="2012",
publisher="Springer Berlin Heidelberg",
address="Berlin, Heidelberg",
pages="702--715",
isbn="978-3-642-33765-9"
}

@INPROCEEDINGS{MedianFlow,
  author={Kalal, Zdenek and Mikolajczyk, Krystian and Matas, Jiri},
  booktitle={2010 20th International Conference on Pattern Recognition}, 
  title={{Forward-Backward Error: Automatic Detection of Tracking Failures}}, 
  year={2010},
  volume={},
  number={},
  pages={2756-2759},
  doi={10.1109/ICPR.2010.675}}

@article{ASMS,
title = {{Robust scale-adaptive mean-shift for tracking}},
journal = "Pattern Recognition Letters",
volume = "49",
pages = "250-258",
year = "2014",
issn = "0167-8655",
doi = "https://doi.org/10.1016/j.patrec.2014.03.025",
url = "https://www.sciencedirect.com/science/article/pii/S0167865514001056",
author = "Tomas Vojir and Jana Noskova and Jiri Matas"
}

@misc{ASMS-impl,
  author = {Tomas Vojir and Jana Noskova and Jiri Matas},
  title = {{Scale adaptive mean-shift tracker}},
  year = {2015},
  howpublished = {\url{https://github.com/vojirt/asms}}
}

@InProceedings{siamfc,
author="Bertinetto, Luca
and Valmadre, Jack
and Henriques, Jo{\~a}o F.
and Vedaldi, Andrea
and Torr, Philip H. S.",
editor="Hua, Gang
and J{\'e}gou, Herv{\'e}",
title={{Fully-Convolutional Siamese Networks for Object Tracking}},
booktitle="Computer Vision -- ECCV 2016 Workshops",
year="2016",
publisher="Springer International Publishing",
address="Cham",
pages="850--865",
isbn="978-3-319-48881-3"
}

@InProceedings{siamrpn,
author = {Li, Bo and Yan, Junjie and Wu, Wei and Zhu, Zheng and Hu, Xiaolin},
title = {{High Performance Visual Tracking With Siamese Region Proposal Network}},
booktitle = {Proceedings of the IEEE Conference on Computer Vision and Pattern Recognition (CVPR)},
month = {June},
year = {2018}
}

@InProceedings{siamrpnpp,
author = {Li, Bo and Wu, Wei and Wang, Qiang and Zhang, Fangyi and Xing, Junliang and Yan, Junjie},
title = {{SiamRPN++: Evolution of Siamese Visual Tracking With Very Deep Networks}},
booktitle = {Proceedings of the IEEE/CVF Conference on Computer Vision and Pattern Recognition (CVPR)},
month = {June},
year = {2019}
}

@InProceedings{dasiamrpn,
author = {Zhu, Zheng and Wang, Qiang and Li, Bo and Wu, Wei and Yan, Junjie and Hu, Weiming},
title = {{Distractor-aware Siamese Networks for Visual Object Tracking}},
booktitle = {Proceedings of the European Conference on Computer Vision (ECCV)},
month = {September},
year = {2018}
}

@InProceedings{VOT2015,
author = {Kristan, Matej and Matas, Jiri and Leonardis, Ales and Felsberg, Michael and Cehovin, Luka and Fernandez, Gustavo and Vojir, Tomas and Hager, Gustav and Nebehay, Georg and Pflugfelder, Roman},
title = {{The Visual Object Tracking VOT2015 Challenge Results}},
booktitle = {Proceedings of the IEEE International Conference on Computer Vision (ICCV) Workshops},
month = {December},
year = {2015}
}

@inproceedings{VOT2016,
author = {Kristan, Matej and Leonardis, Ales and Matas, Jiri and Felsberg, Michael and Pflugfelder, Roman and Čehovin Zajc, Luka and Vojír, Tomáš and Häger, Gustav and Lukežič, Alan and Fernandez Dominguez, Gustavo and Gupta, Abhinav and Petrosino, Alfredo and Memarmoghadam, Alireza and Garcia-Martin, Alvaro and Montero, Andrés and Vedaldi, Andrea and Robinson, Andreas and Ma, Andy and Varfolomieiev, Anton and Chi, Zhizhen},
year = {2016},
month = {10},
pages = {777-823},
title = {{The Visual Object Tracking VOT2016 challenge results}},
booktitle={{Computer Vision -- ECCV 2016 Workshops}},
volume = {9914},
isbn = {978-3-319-48880-6},
doi = {10.1007/978-3-319-48881-3_54}
}

@misc{xie2025cst,
      title={{CST Anti-UAV: A Thermal Infrared Benchmark for Tiny UAV Tracking in Complex Scenes}}, 
      author={Bin Xie and Congxuan Zhang and Fagan Wang and Peng Liu and Feng Lu and Zhen Chen and Weiming Hu},
      year={2025},
      eprint={2507.23473},
      archivePrefix={arXiv},
      primaryClass={cs.CV},
      url={https://arxiv.org/abs/2507.23473}, 
}

@misc{anti_uav_original,
      title={{Anti-UAV: A Large Multi-Modal Benchmark for UAV Tracking}}, 
      author={Nan Jiang and Kuiran Wang and Xiaoke Peng and Xuehui Yu and Qiang Wang and Junliang Xing and Guorong Li and Jian Zhao and Guodong Guo and Zhenjun Han},
      year={2021},
      eprint={2101.08466},
      archivePrefix={arXiv},
      primaryClass={cs.CV},
      url={https://arxiv.org/abs/2101.08466}, 
}

@ARTICLE{anti_uav410,
  author={Huang, Bo and Li, Jianan and Chen, Junjie and Wang, Gang and Zhao, Jian and Xu, Tingfa},
  journal={IEEE Transactions on Pattern Analysis and Machine Intelligence}, 
  title={{Anti-UAV410: A Thermal Infrared Benchmark and Customized Scheme for Tracking Drones in the Wild}}, 
  year={2024},
  volume={46},
  number={5},
  pages={2852-2865},
  doi={10.1109/TPAMI.2023.3335338}}

@misc{anti_uav600,
      title={{Evidential Detection and Tracking Collaboration: New Problem, Benchmark and Algorithm for Robust Anti-UAV System}}, 
      author={Xue-Feng Zhu and Tianyang Xu and Jian Zhao and Jia-Wei Liu and Kai Wang and Gang Wang and Jianan Li and Qiang Wang and Lei Jin and Zheng Zhu and Junliang Xing and Xiao-Jun Wu},
      year={2023},
      eprint={2306.15767},
      archivePrefix={arXiv},
      primaryClass={cs.CV},
      url={https://arxiv.org/abs/2306.15767}, 
}

@INPROCEEDINGS{Henning_2023,
  author={Henning, Matti and Buchholz, Michael and Dietmayer, Klaus},
  booktitle={2023 IEEE Intelligent Vehicles Symposium (IV)}, 
  title={{The Impact of Frame-Dropping on Performance and Energy Consumption for Multi-Object Tracking}}, 
  year={2023},
  volume={},
  number={},
  pages={1-6},
  doi={10.1109/IV55152.2023.10186653}}

@article{wang2020temporal,
author = {Wang, Xuan and Hu, Yu Hen and Radwin, Robert G. and Lee, John D.},
title = {{Temporal Frame Sub-Sampling for Video Object Tracking}},
year = {2020},
issue_date = {Jun 2020},
publisher = {Kluwer Academic Publishers},
address = {USA},
volume = {92},
number = {6},
issn = {1939-8018},
url = {https://doi.org/10.1007/s11265-019-01488-z},
doi = {10.1007/s11265-019-01488-z},
journal = {J. Signal Process. Syst.},
month = jun,
pages = {569–581},
numpages = {13}
}

@InProceedings{hog_thermal,
author = {Gundogdu, Erhan and Koc, Aykut and Solmaz, Berkan and Hammoud, Riad I. and Aydin Alatan, A.},
title = {{Evaluation of Feature Channels for Correlation-Filter-Based Visual Object Tracking in Infrared Spectrum}},
booktitle = {Proceedings of the IEEE Conference on Computer Vision and Pattern Recognition (CVPR) Workshops},
month = {June},
year = {2016}
}

@misc{siamfc-pytorch,
  author = {Huang, Lianghua},
  title = {{siamfc-pytorch: A Clean PyTorch Implementation of SiamFC}},
  year = {2020},
  howpublished = {\url{https://github.com/huanglianghua/siamfc-pytorch}}
}

@misc{siamrpn-pytorch,
  author = {Huang, Lianghua},
  title = {siamrpn-pytorch},
  year = {2020},
  publisher = {GitHub},
  howpublished = {\url{https://github.com/huanglianghua/siamrpn-pytorch}}
}

@misc{nanotrack,
  author = {Chu, Honglin},
  title = {{NanoTrack: Deep Learning-Based Mobile Model Deployment for Object Tracking}},
  year = {2022},
  publisher = {GitHub},
  howpublished = {\url{https://github.com/HonglinChu/NanoTrack}}
}

@misc{siamtrackers-nanotrack,
  author = {Chu, Honglin},
  title = {{SiamTrackers: NanoTrack Training Repository}},
  year = {2020},
  publisher = {GitHub},
  howpublished = {\url{https://github.com/HonglinChu/SiamTrackers/tree/master/NanoTrack}}
}

@misc{opencv-zoo-vittrack,
  author = {Bradski, G.},
  title = {{OpenCV Model Zoo: ViTTrack}},
  year = {2025},
  publisher = {GitHub},
  howpublished = {\url{https://github.com/opencv/opencv_zoo/tree/main/models/object_tracking_vittrack}}
}

@ARTICLE{got10k,
  author={Huang, Lianghua and Zhao, Xin and Huang, Kaiqi},
  journal={IEEE Transactions on Pattern Analysis and Machine Intelligence}, 
  title={{GOT-10k: A Large High-Diversity Benchmark for Generic Object Tracking in the Wild}}, 
  year={2021},
  volume={43},
  number={5},
  pages={1562-1577},
  doi={10.1109/TPAMI.2019.2957464}}

@InProceedings{lasot,
author = {Fan, Heng and Lin, Liting and Yang, Fan and Chu, Peng and Deng, Ge and Yu, Sijia and Bai, Hexin and Xu, Yong and Liao, Chunyuan and Ling, Haibin},
title = {{LaSOT: A High-Quality Benchmark for Large-Scale Single Object Tracking}},
booktitle = {Proceedings of the IEEE/CVF Conference on Computer Vision and Pattern Recognition (CVPR)},
month = {June},
year = {2019}
}

@InProceedings{vot_tir2015,
author = {Felsberg, Michael and Berg, Amanda and Hager, Gustav and Ahlberg, Jorgen and Kristan, Matej and Matas, Jiri and Leonardis, Ales and Cehovin, Luka and Fernandez, Gustavo and Vojir, Tomas and Nebehay, Georg and Pflugfelder, Roman},
title = {{The Thermal Infrared Visual Object Tracking VOT-TIR2015 Challenge Results}},
booktitle = {Proceedings of the IEEE International Conference on Computer Vision (ICCV) Workshops},
month = {December},
year = {2015}
}

@inproceedings{vot_tir2016,
author = {Felsberg, Michael and Kristan, Matej and Matas, Jiri and Leonardis, Ales and Pflugfelder, Roman and Häger, Gustav and Berg, Amanda and Eldesokey, Abdelrahman and Ahlberg, Jörgen and Čehovin Zajc, Luka and Vojír, Tomáš and Lukežič, Alan and Fernandez Dominguez, Gustavo and Petrosino, Alfredo and Garcia-Martin, Alvaro and Montero, Andrés and Varfolomieiev, Anton and Erdem, Aykut and Han, Bohyung and He, Zhenyu},
year = {2016},
month = {10},
pages = {824-849},
title = {{The Thermal Infrared Visual Object Tracking VOT-TIR2016 Challenge Results}},
booktitle="Computer Vision -- ECCV 2016 Workshops",
volume = {9914},
isbn = {978-3-319-48880-6},
doi = {10.1007/978-3-319-48881-3_55}
}

@ARTICLE{lsotb_tir,
  author={Liu, Qiao and Li, Xin and Yuan, Di and Yang, Chao and Chang, Xiaojun and He, Zhenyu},
  journal={IEEE Transactions on Neural Networks and Learning Systems}, 
  title={{LSOTB-TIR: A Large-Scale High-Diversity Thermal Infrared Single Object Tracking Benchmark}}, 
  year={2024},
  volume={35},
  number={7},
  pages={9844-9857},
  doi={10.1109/TNNLS.2023.3236895}}

@misc{uavdb,
      title={{UAVDB: Point-Guided Masks for UAV Detection and Segmentation}}, 
      author={Yu-Hsi Chen},
      year={2025},
      eprint={2409.06490},
      archivePrefix={arXiv},
      primaryClass={cs.CV},
      url={https://arxiv.org/abs/2409.06490}, 
}

@ARTICLE{drone_detection,
  author = {Pawełczyk, Maciej Ł. and Wojtyra, Marek and others},
  journal={IEEE Access}, 
  title={{Real World Object Detection Dataset for Quadcopter Unmanned Aerial Vehicle Detection}}, 
  year={2020},
  volume={8},
  number={},
  pages={174394-174409},
  doi={10.1109/ACCESS.2020.3026192},
  shorthand = {Pawelczyk et al.}
}

@article{purdue_uav,
author = {Dong Hye Ye and Jing Li and Qiulin Chen and Juan Wachs and Charles Bouman},
title = {{Deep Learning for Moving Object Detection and Tracking from a Single Camera in Unmanned Aerial Vehicles (UAVs)}},
journal = {Electronic Imaging},
volume = {30},
number = {10},
pages = {466-1--466-1},
doi = {10.2352/ISSN.2470-1173.2018.10.IMAWM-466},
url = {https://library.imaging.org/ei/articles/30/10/art00017},
year = {2018}, 
}

@ARTICLE{drone_vs_bird,
  author={Coluccia, Angelo and Fascista, Alessio and Sommer, Lars and Schumann, Arne and Dimou, Anastasios and Zarpalas, Dimitrios},
  journal={IEEE Open Journal of Signal Processing}, 
  title={{The Drone-vs-Bird Detection Grand Challenge at ICASSP 2023: A Review of Methods and Results}}, 
  year={2024},
  volume={5},
  number={},
  pages={766-779},
  doi={10.1109/OJSP.2024.3379073}}

@ARTICLE{flying_objects,
  author={Rozantsev, Artem and Lepetit, Vincent and Fua, Pascal},
  journal={IEEE Transactions on Pattern Analysis and Machine Intelligence}, 
  title={{Detecting Flying Objects Using a Single Moving Camera}}, 
  year={2017},
  volume={39},
  number={5},
  pages={879-892},
  doi={10.1109/TPAMI.2016.2564408}}

@InProceedings{irbfd,
    author    = {Fang, Houzhang and Wang, Xiaolin and Li, Zengyang and Wang, Lu and Li, Qingshan and Chang, Yi and Yan, Luxin},
    title     = {{Detection-Friendly Nonuniformity Correction: A Union Framework for Infrared UAV Target Detection}},
    booktitle = {Proceedings of the IEEE/CVF Conference on Computer Vision and Pattern Recognition (CVPR)},
    month     = {June},
    year      = {2025},
    pages     = {11898-11907}
}

@misc{sirst_uavb,
doi = {10.21227/7ey9-fb32},
url = {https://dx.doi.org/10.21227/7ey9-fb32},
author = {Jiangnan Yang and Shuangli Liu and Jingjun Wu and Xueli Huang},
howpublished = {IEEE Dataport},
title = {{SIRST-UAVB: Single frame infrared small target dataset - UAV and birds.}},
year = {2024} }

@InProceedings{irstd1k,
    author    = {Zhang, Mingjin and Zhang, Rui and Yang, Yuxiang and Bai, Haichen and Zhang, Jing and Guo, Jie},
    title     = {{ISNet: Shape Matters for Infrared Small Target Detection}},
    booktitle = {Proceedings of the IEEE/CVF Conference on Computer Vision and Pattern Recognition (CVPR)},
    month     = {June},
    year      = {2022},
    pages     = {877-886}
}

@misc{visiodect,
doi = {10.21227/n27q-7e06},
url = {https://dx.doi.org/10.21227/n27q-7e06},
author = {Simeon Okechukwu Ajakwe and Vivian Ukamaka Ihekoronye and Golam Mohtasin and Rubina Akter and Ali Aouto and Dong Seong Kim and Jae Min Lee},
howpublished = {IEEE Dataport},
title = {{VisioDECT Dataset: An Aerial Dataset for Scenario-Based Multi-Drone Detection and Identification}},
year = {2022} }

@article{det_fly,
  author={Zheng, Ye and Chen, Zhang and Lv, Dailin and Li, Zhixing and Lan, Zhenzhong and Zhao, Shiyu},
  journal={IEEE Robotics and Automation Letters}, 
  title={{Air-to-Air Visual Detection of Micro-UAVs: An Experimental Evaluation of Deep Learning}}, 
  year={2021},
  volume={6},
  number={2},
  pages={1020-1027}}

@article{uav_eagle,
  doi = {10.55417/fr.2022009},
  url = {https://doi.org/10.55417/fr.2022009},
  year = {2022},
  month = mar,
  publisher = {Field Robotics Publication Society},
  volume = {2},
  number = {1},
  pages = {222--240},
  author = {Antonella Bari{\v{s}}i{\'{c}} and Frano Petric and Stjepan Bogdan},
  title = {{Brain over Brawn: Using a Stereo Camera to Detect, Track, and Intercept a Faster {UAV} by Reconstructing the Intruder's Trajectory}},
  journal = {Field Robotics}
}

@article{sim2air,
  author = {Antonella Barisic and Frano Petric and Stjepan Bogdan},
  journal = {{IEEE} Robotics and Automation Letters},
  title = {Sim2{A}ir - {S}ynthetic {A}erial {D}ataset for {UAV} {M}onitoring},
  year = {2022},
  month = apr,
  publisher = {Institute of Electrical and Electronics Engineers ({IEEE})},
  volume = {7},
  number = {2},
  pages = {3757-3764},
  doi = {10.1109/lra.2022.3147337}}

@ARTICLE{anti_uav,
  author={Zhao, Jie and Zhang, Jingshu and Li, Dongdong and Wang, Dong},
  journal={IEEE Transactions on Intelligent Transportation Systems}, 
  title={{Vision-Based Anti-UAV Detection and Tracking}}, 
  year={2022},
  volume={23},
  number={12},
  pages={25323-25334},
  doi={10.1109/TITS.2022.3177627}}

@INPROCEEDINGS{multi_view_drone,
  author={Li, Jingtong and Murray, Jesse and Ismaili, Dorina and Schindler, Konrad and Albl, Cenek},
  booktitle={2020 IEEE/RSJ International Conference on Intelligent Robots and Systems (IROS)}, 
  title={{Reconstruction of 3D flight trajectories from ad-hoc camera networks}}, 
  year={2020},
  volume={},
  number={},
  pages={1621-1628},
  doi={10.1109/IROS45743.2020.9341479}}

@ARTICLE{mav_vid,
  author={Rodriguez-Ramos, Alejandro and Rodriguez-Vazquez, Javier and Sampedro, Carlos and Campoy, Pascual},
  journal={IEEE Access}, 
  title={{Adaptive Inattentional Framework for Video Object Detection With Reward-Conditional Training}}, 
  year={2020},
  volume={8},
  number={},
  pages={124451-124466},
  doi={10.1109/ACCESS.2020.3006191}}

@INPROCEEDINGS{mmaud,
  author={Yuan, Shenghai and Yang, Yizhuo and Nguyen, Thien Hoang and Nguyen, Thien-Minh and Yang, Jianfei and Liu, Fen and Li, Jianping and Wang, Han and Xie, Lihua},
  booktitle={2024 IEEE International Conference on Robotics and Automation (ICRA)}, 
  title={{MMAUD: A Comprehensive Multi-Modal Anti-UAV Dataset for Modern Miniature Drone Threats}}, 
  year={2024},
  pages={2745-2751},
  doi={10.1109/ICRA57147.2024.10610957}
}

@article{usc_mcl, 
    title={{Towards Visible and Thermal Drone Monitoring with Convolutional Neural Networks}}, 
    volume={8}, 
    DOI={10.1017/ATSIP.2018.30}, 
    journal={APSIPA Transactions on Signal and Information Processing}, 
    author={Wang, Ye and Chen, Yueru and Choi, Jongmoo and Kuo, C.-C. Jay}, 
    year={2019}, 
    pages={e5}}

@INPROCEEDINGS{drift,
  author={Dadboud, Fardad and Azad, Hamid and Mehta, Varun and Bolic, Miodrag and Mantegh, Iraj},
  booktitle={2025 IEEE/CVF Winter Conference on Applications of Computer Vision (WACV)}, 
  title={{DrIFT: Autonomous Drone Dataset with Integrated Real and Synthetic Data, Flexible Views, and Transformed Domains}}, 
  year={2025},
  volume={},
  number={},
  pages={6900-6910},
  doi={10.1109/WACV61041.2025.00671}}

@InProceedings{aircraft_context,
    author    = {Steininger, Daniel and Widhalm, Verena and Simon, Julia and Kriegler, Andreas and Sulzbachner, Christoph},
    title     = {{The Aircraft Context Dataset: Understanding and Optimizing Data Variability in Aerial Domains}},
    booktitle = {Proceedings of the IEEE/CVF International Conference on Computer Vision (ICCV) Workshops},
    month     = {October},
    year      = {2021},
    pages     = {3823-3832}
}

@misc{rfuav,
      title={{RFUAV: A Benchmark Dataset for Unmanned Aerial Vehicle Detection and Identification}}, 
      author={Rui Shi and Xiaodong Yu and Shengming Wang and Yijia Zhang and Lu Xu and Peng Pan and Chunlai Ma},
      year={2025},
      eprint={2503.09033},
      archivePrefix={arXiv},
      primaryClass={cs.RO},
      url={https://arxiv.org/abs/2503.09033}, 
}

@ARTICLE{deep_tir_features,
  author={Zhang, Lichao and Gonzalez-Garcia, Abel and van de Weijer, Joost and Danelljan, Martin and Khan, Fahad Shahbaz},
  journal={IEEE Transactions on Image Processing}, 
  title={{Synthetic Data Generation for End-to-End Thermal Infrared Tracking}}, 
  year={2019},
  volume={28},
  number={4},
  pages={1837-1850},
  doi={10.1109/TIP.2018.2879249}}

@misc{peng2024vasttrackvastcategoryvisual,
      title={{VastTrack: Vast Category Visual Object Tracking}}, 
      author={Liang Peng and Junyuan Gao and Xinran Liu and Weihong Li and Shaohua Dong and Zhipeng Zhang and Heng Fan and Libo Zhang},
      year={2024},
      eprint={2403.03493},
      archivePrefix={arXiv},
      primaryClass={cs.CV},
      url={https://arxiv.org/abs/2403.03493}, 
}

@article{fu2023siamese,
  author  = {Fu, Changhong and Lu, Kunhan and Zheng, Guangze and Ye, Junjie and Cao, Ziang and Li, Bowen and Lu, Geng},
  title   = {Siamese Object Tracking for Unmanned Aerial Vehicle: A Review and Comprehensive Analysis},
  journal = {Artificial Intelligence Review},
  volume  = {56},
  number  = {Suppl 1},
  pages   = {1417--1477},
  year    = {2023},
  doi     = {10.1007/s10462-023-10558-5}
}

@inproceedings{kang2023hit,
  author    = {Kang, Ben and Chen, Xin and Wang, Dong and Peng, Houwen and Lu, Huchuan},
  title     = {Exploring Lightweight Hierarchical Vision Transformers for Efficient Visual Tracking},
  booktitle = {Proceedings of the IEEE/CVF International Conference on Computer Vision (ICCV)},
  pages     = {9612--9621},
  year      = {2023}
}

@inproceedings{wei2024litetrack,
  author    = {Wei, Qingmao and Zeng, Bi and Liu, Jianqi and He, Li and Zeng, Guotian},
  title     = {{LiteTrack}: Layer Pruning with Asynchronous Feature Extraction for Lightweight and Efficient Visual Tracking},
  booktitle = {IEEE International Conference on Robotics and Automation (ICRA)},
  pages     = {4968--4975},
  year      = {2024},
  doi       = {10.1109/ICRA57147.2024.10610022}
}

@inproceedings{li2017dtb70,
  author    = {Li, Siyi and Yeung, Dit-Yan},
  title     = {Visual Object Tracking for Unmanned Aerial Vehicles: A Benchmark and New Motion Models},
  booktitle = {Proceedings of the AAAI Conference on Artificial Intelligence},
  volume    = {31},
  number    = {1},
  pages     = {4140--4146},
  year      = {2017},
  doi       = {10.1609/aaai.v31i1.11205}
}

@article{henriques2014high,
  title={High-speed tracking with kernelized correlation filters},
  author={Henriques, Jo{\~a}o F and Caseiro, Rui and Martins, Pedro and Batista, Jorge},
  journal={IEEE transactions on pattern analysis and machine intelligence},
  volume={37},
  number={3},
  pages={583--596},
  year={2014},
  publisher={IEEE}
}
}
\clearpage
\section{Appendix}
\begin{figure}[ht]
    \centering
    \includegraphics[width=\linewidth]{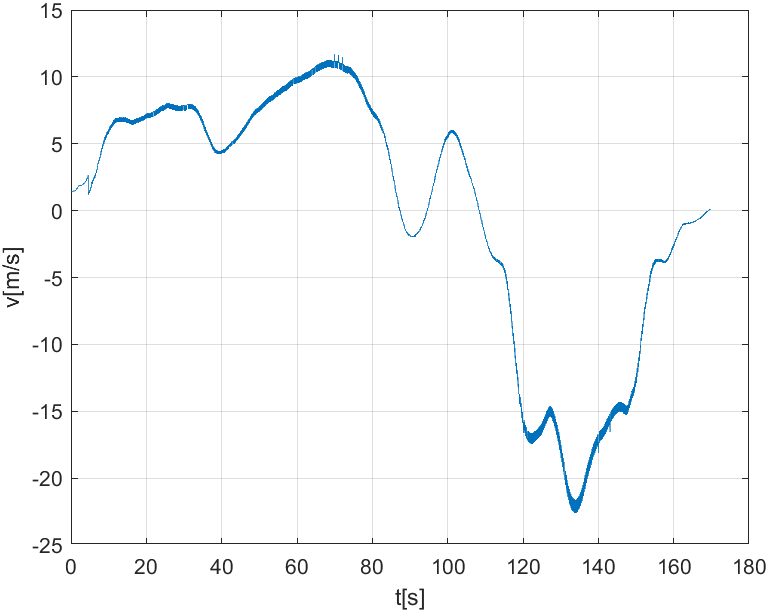}
    \caption{Relative closing velocity between the drone and the camera during the recording flight from which Video sequences 1 and 2 were cut.}
    \label{fig:velo_plot}
\end{figure}

\begin{figure*}[t]
    \centering
    \includegraphics[width=\linewidth]{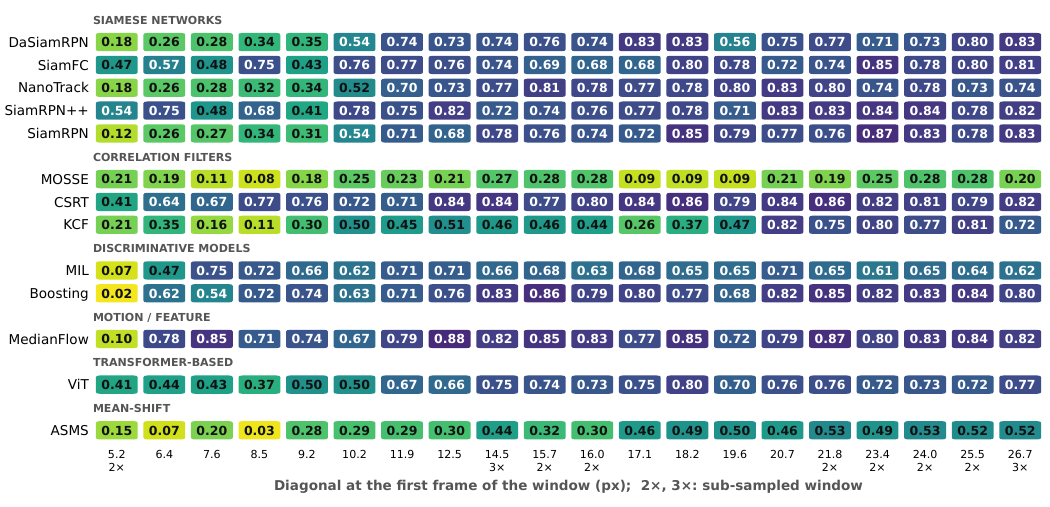}
    \caption{Expected average overlap of every tracker on each window of the Minimum Initialization Size Study, over sequence lengths of 20 to 50 frames (darker is better). Columns are ordered by the diagonal of the target in the first frame of the window; 2$\times$ and 3$\times$ mark the sub-sampled windows. \Cref{fig:tracker_failures_by_size} gives the failures and crashes on the same windows.}
    \label{fig:size_eao}
\end{figure*}

\begin{figure*}[htpb]
    \centering

    \begin{subfigure}[b]{0.72\textwidth}
        \centering
        \includegraphics[width=\linewidth]{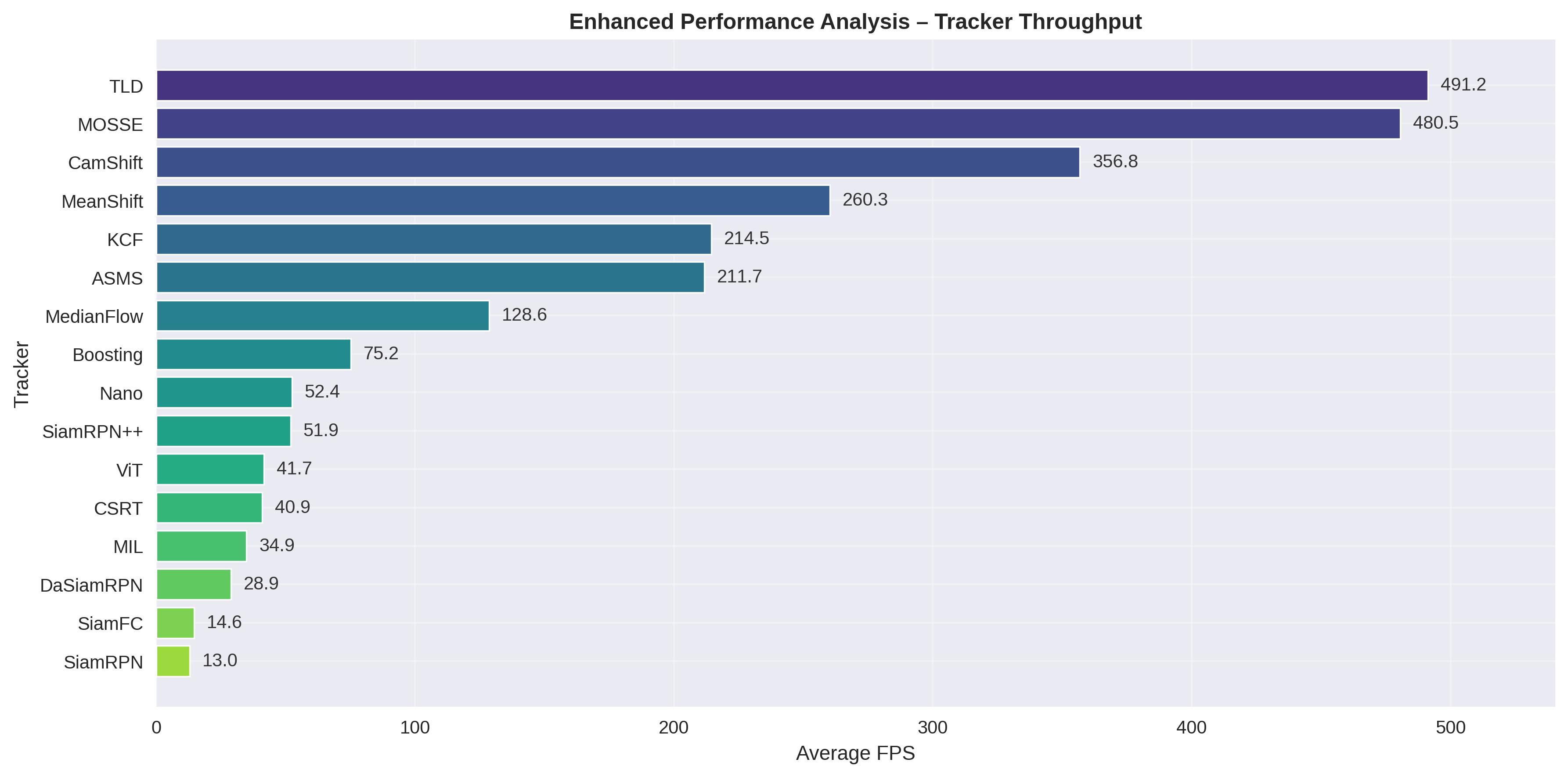}
        \caption{Baseline experiment.}
        \label{fig:performance_analysis}
    \end{subfigure}

    \vspace{0.15cm}

    \begin{subfigure}[b]{0.72\textwidth}
        \centering
        \includegraphics[width=\linewidth]{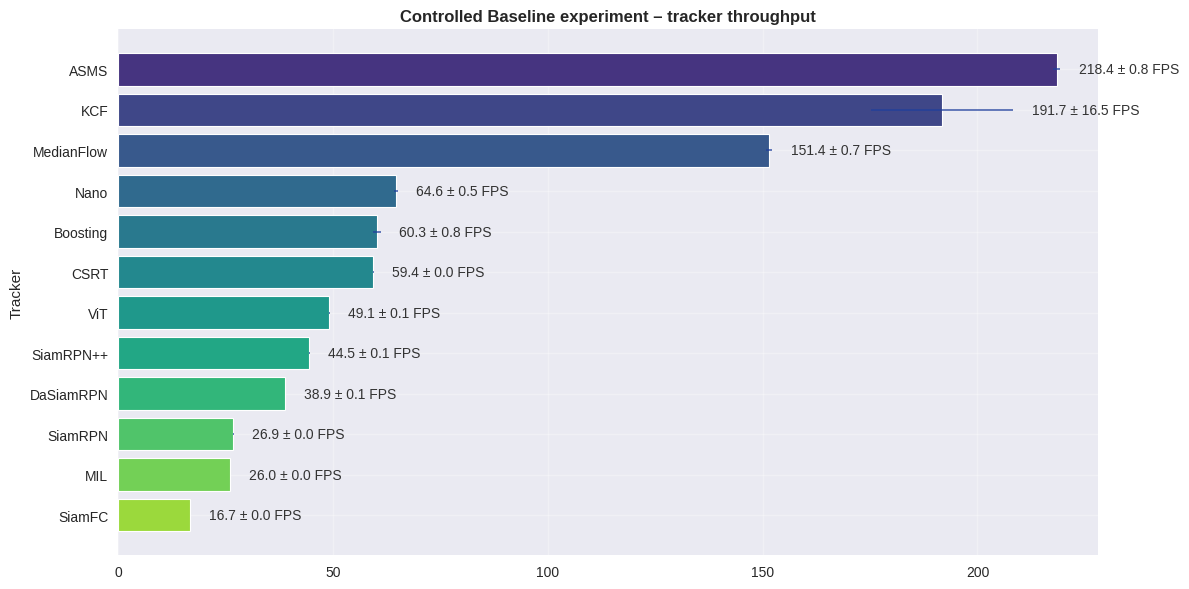}
        \caption{Controlled baseline (10 reruns).}
        \label{fig:performance_analysis_controlled_baseline}
    \end{subfigure}

    \vspace{0.15cm}

    \begin{subfigure}[b]{0.72\textwidth}
        \centering
        \includegraphics[width=\linewidth]{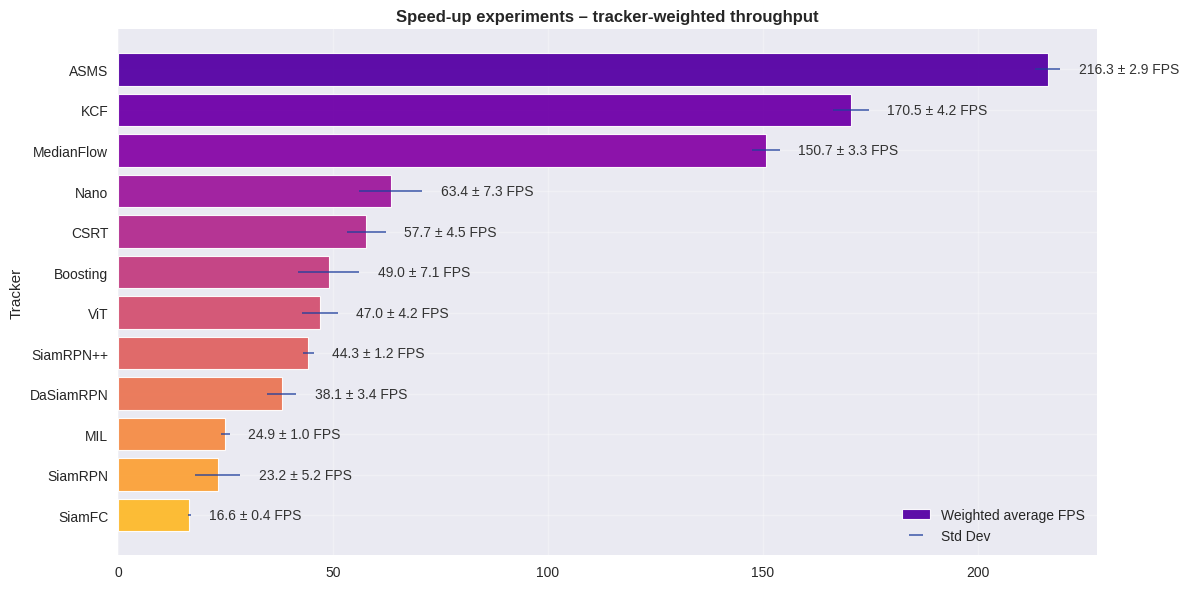}
        \caption{Temporal sub-sampling (Weighted average).}
        \label{fig:performance_analysis_speed_up}
    \end{subfigure}

    \caption{Tracker performance analysis across three different experimental setups: (a) Baseline (15\,W), (b) Controlled Baseline with reruns (25\,W), and (c) Temporal Sub-sampling (25\,W). The three trackers excluded after the baseline and MOSSE are not shown in (b) and (c).}
    \label{fig:three_experiments_comparison}
\end{figure*}

This appendix provides supplementary experimental results and details of the reviewed datasets. First, \cref{fig:three_experiments_comparison} presents plots of the average tracking performance in frames per second across the experiments previously described in \cref{sec:experiments}. \Cref{fig:size_eao} gives the expected average overlap of every tracker on each window of the Minimum Initialization Size Study (\cref{subsec:min_init_size}), and \cref{fig:velo_plot} the relative closing velocity between the drone and the camera. Additionally, \cref{tab:tracking_datasets} and \cref{tab:detection_datasets} provide an overview of the drone-tracking and detection datasets discussed in \cref{sec:related-benchmarks}.

\begin{figure*}[tp]
    \centering
    \includegraphics[width=\linewidth]{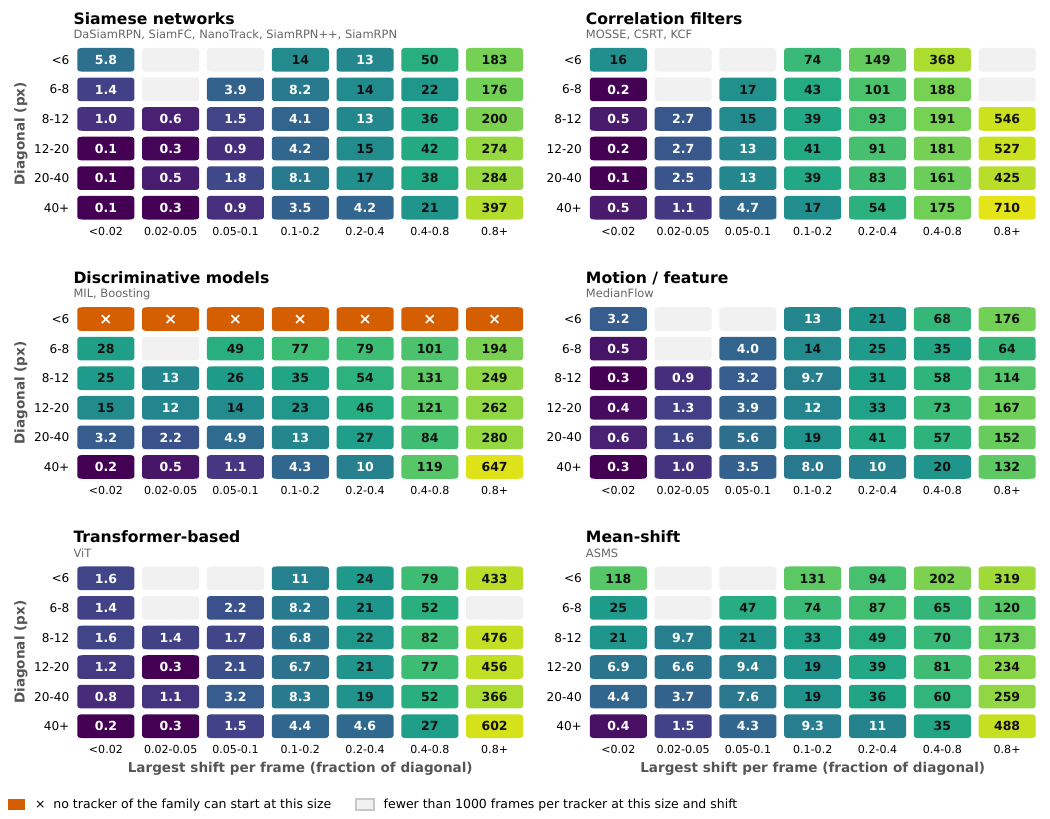}
    \caption{Track loss by target size and target motion together, pooled over the four public benchmarks, one panel per tracker family, in failures per 1000 evaluated frames (darker is more stable). $\times$ marks sizes at which no tracker of the family can be initialized; grey cells hold fewer than 1000 frames per tracker.}
    \label{fig:public_size_motion}
\end{figure*}

\begin{figure}[tp]
    \centering
    \includegraphics[width=\linewidth]{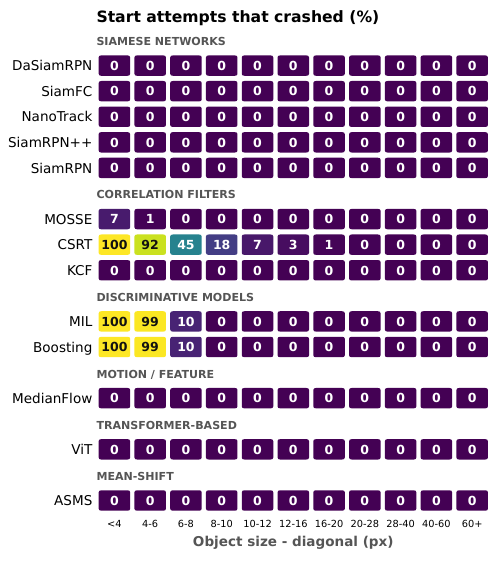}
    \caption{Share of start attempts that crashed, in percent, by target size, pooled over the four public benchmarks. A crash is a tracker process that fails or does not answer within the time limit when it is (re-)initialized.}
    \label{fig:public_crashes}
\end{figure}

\begin{figure*}[tp]
    \centering
    \includegraphics[width=\linewidth]{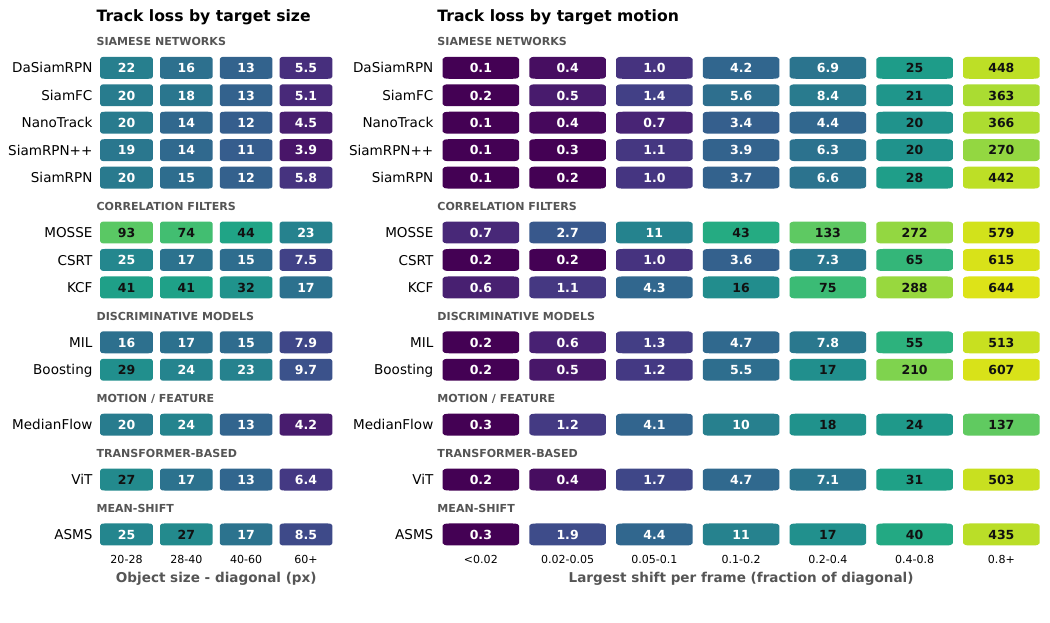}
    \caption{Anti-UAV300 (318 sequences): track loss in failures per 1000 evaluated frames by target size (left) and by target motion (right). Darker is more stable. Sizes that the dataset hardly contains are not drawn.}
    \label{fig:public_antiuav300}
\end{figure*}

\begin{figure*}[tp]
    \centering
    \includegraphics[width=\linewidth]{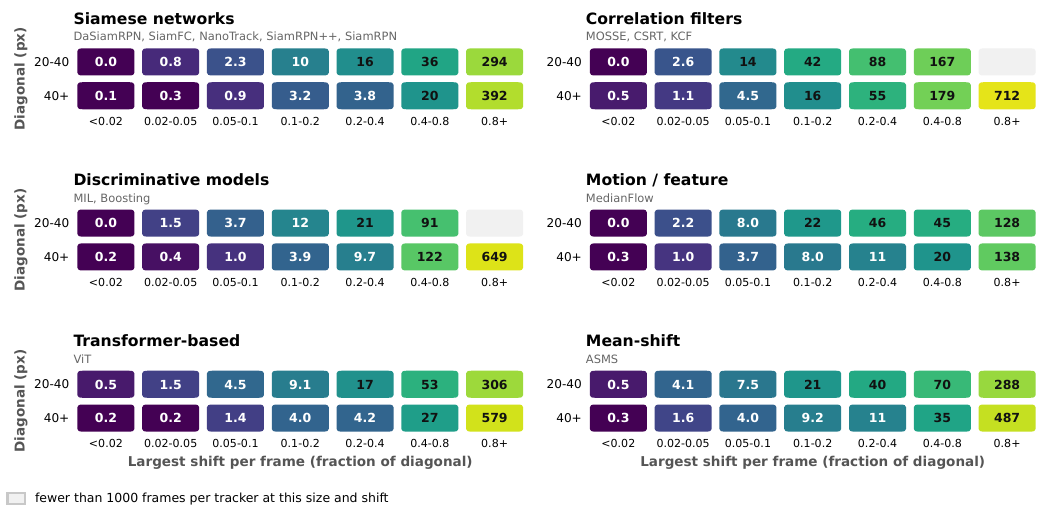}
    \caption{Anti-UAV300: track loss by target size and target motion together, one panel per tracker family, in failures per 1000 evaluated frames (darker is more stable). Grey cells hold fewer than 1000 frames per tracker.}
    \label{fig:public_antiuav300_size_motion}
\end{figure*}

\begin{figure*}[tp]
    \centering
    \includegraphics[width=\linewidth]{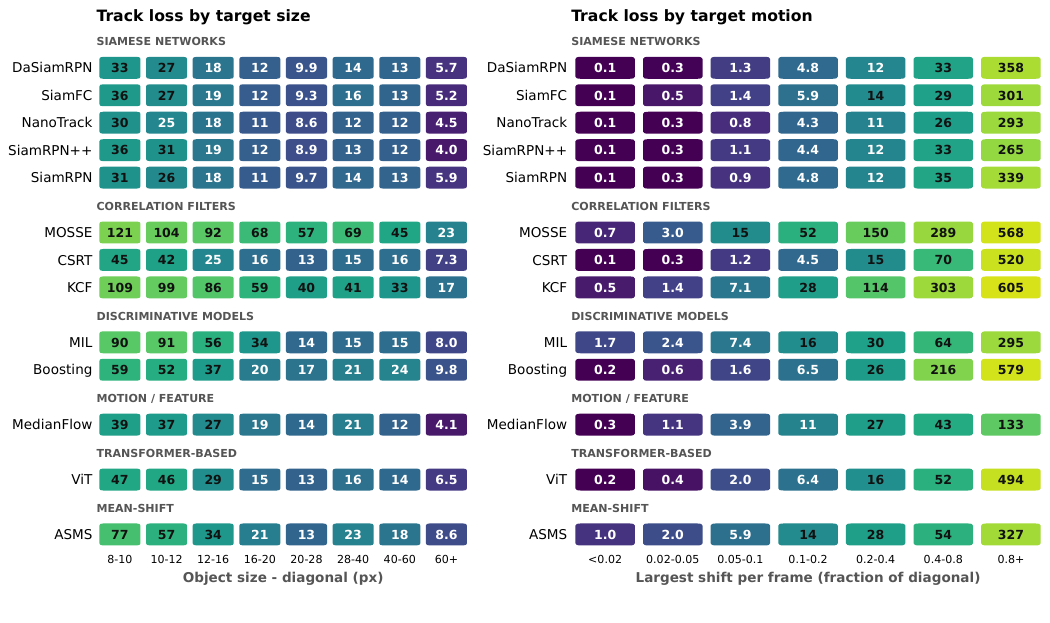}
    \caption{Anti-UAV410 (410 sequences): track loss in failures per 1000 evaluated frames by target size (left) and by target motion (right). Darker is more stable. Sizes that the dataset hardly contains are not drawn.}
    \label{fig:public_antiuav410}
\end{figure*}

\begin{figure*}[tp]
    \centering
    \includegraphics[width=\linewidth]{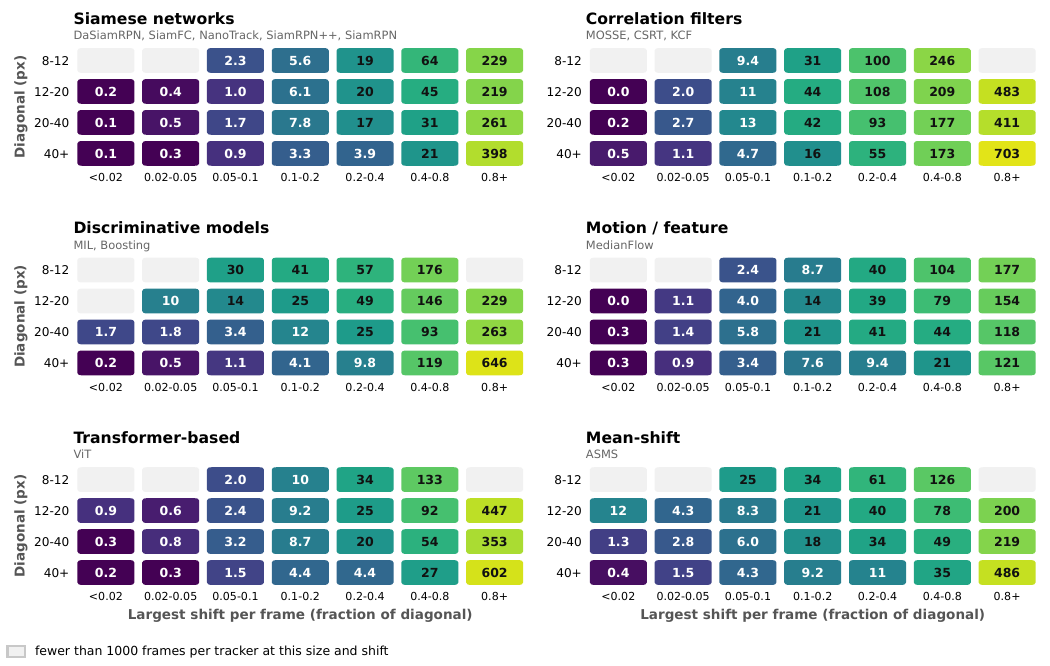}
    \caption{Anti-UAV410: track loss by target size and target motion together, one panel per tracker family, in failures per 1000 evaluated frames (darker is more stable). Grey cells hold fewer than 1000 frames per tracker.}
    \label{fig:public_antiuav410_size_motion}
\end{figure*}

\begin{figure*}[tp]
    \centering
    \includegraphics[width=\linewidth]{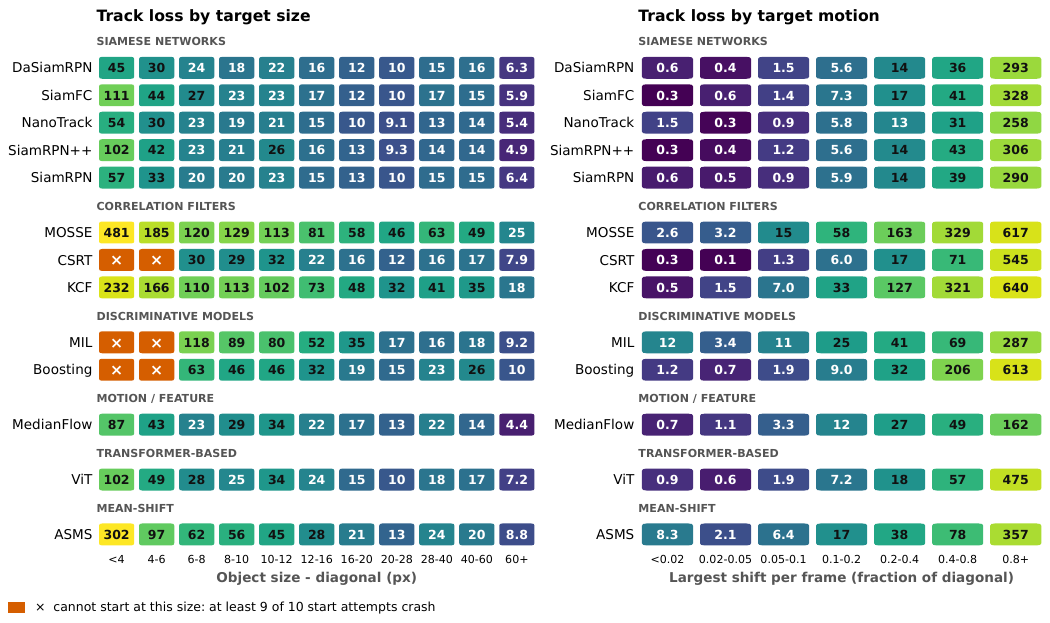}
    \caption{Anti-UAV600 (199 annotated sequences): track loss in failures per 1000 evaluated frames by target size (left) and by target motion (right). Darker is more stable. $\times$ marks sizes at which a tracker cannot be initialized. Sizes that the dataset hardly contains are not drawn.}
    \label{fig:public_antiuav600}
\end{figure*}

\begin{figure*}[tp]
    \centering
    \includegraphics[width=\linewidth]{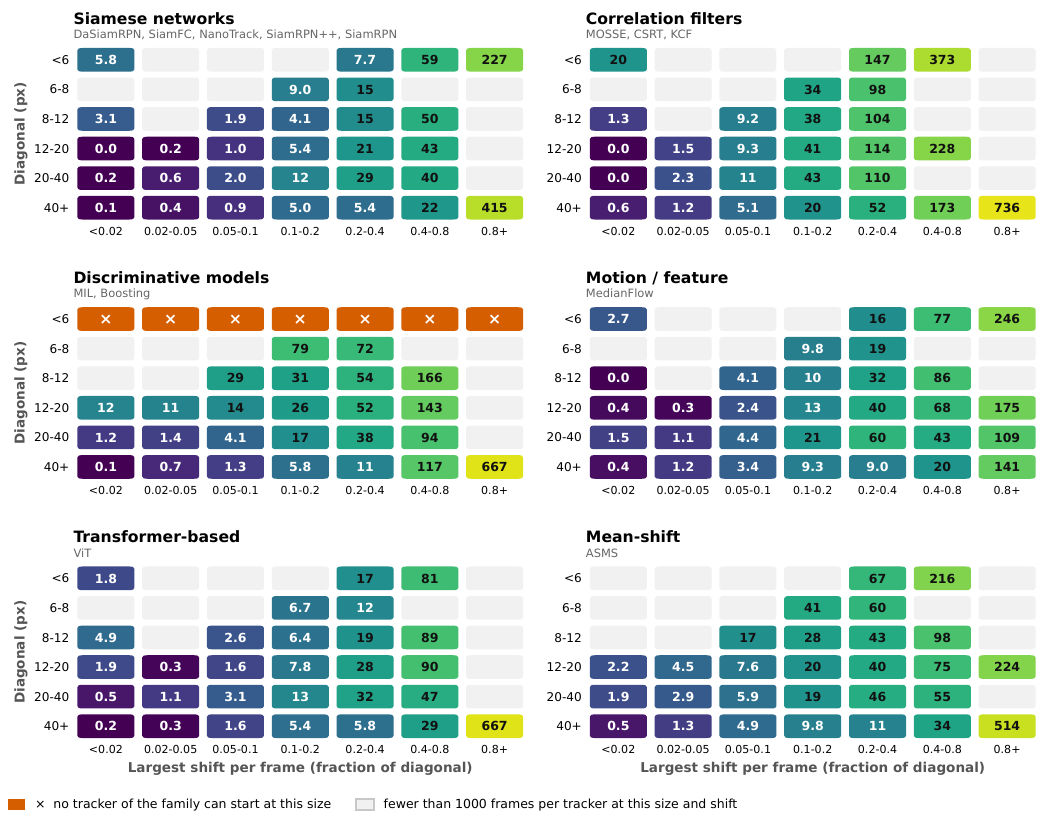}
    \caption{Anti-UAV600: track loss by target size and target motion together, one panel per tracker family, in failures per 1000 evaluated frames (darker is more stable). $\times$ marks sizes at which no tracker of the family can be initialized; grey cells hold fewer than 1000 frames per tracker.}
    \label{fig:public_antiuav600_size_motion}
\end{figure*}

\begin{figure*}[tp]
    \centering
    \includegraphics[width=\linewidth]{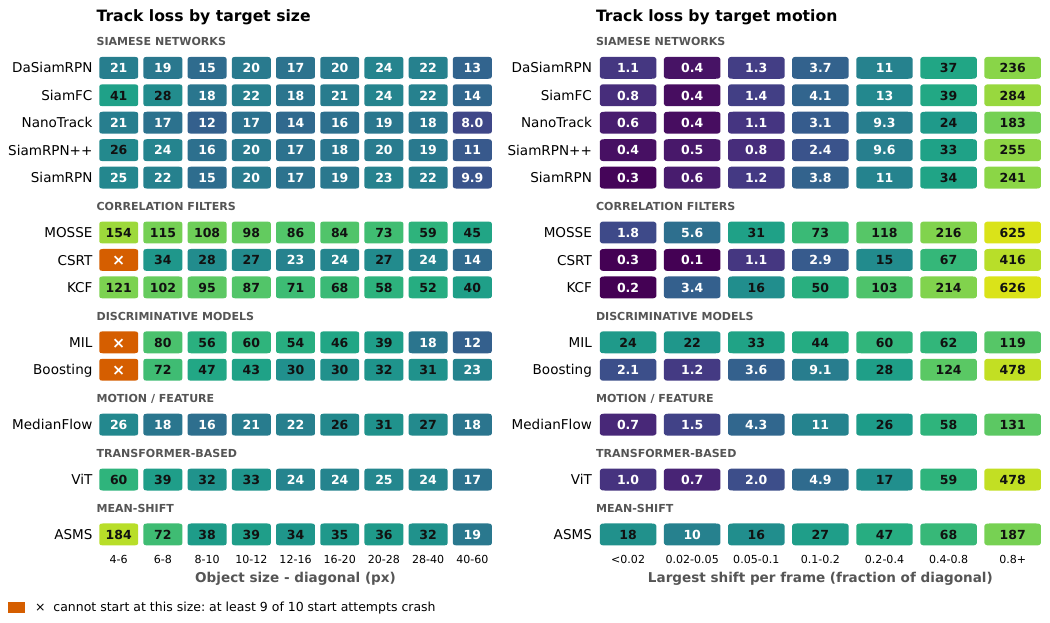}
    \caption{CST Anti-UAV (220 sequences): track loss in failures per 1000 evaluated frames by target size (left) and by target motion (right). Darker is more stable. $\times$ marks sizes at which a tracker cannot be initialized. Sizes that the dataset hardly contains are not drawn.}
    \label{fig:public_cst}
\end{figure*}

\begin{figure*}[tp]
    \centering
    \includegraphics[width=\linewidth]{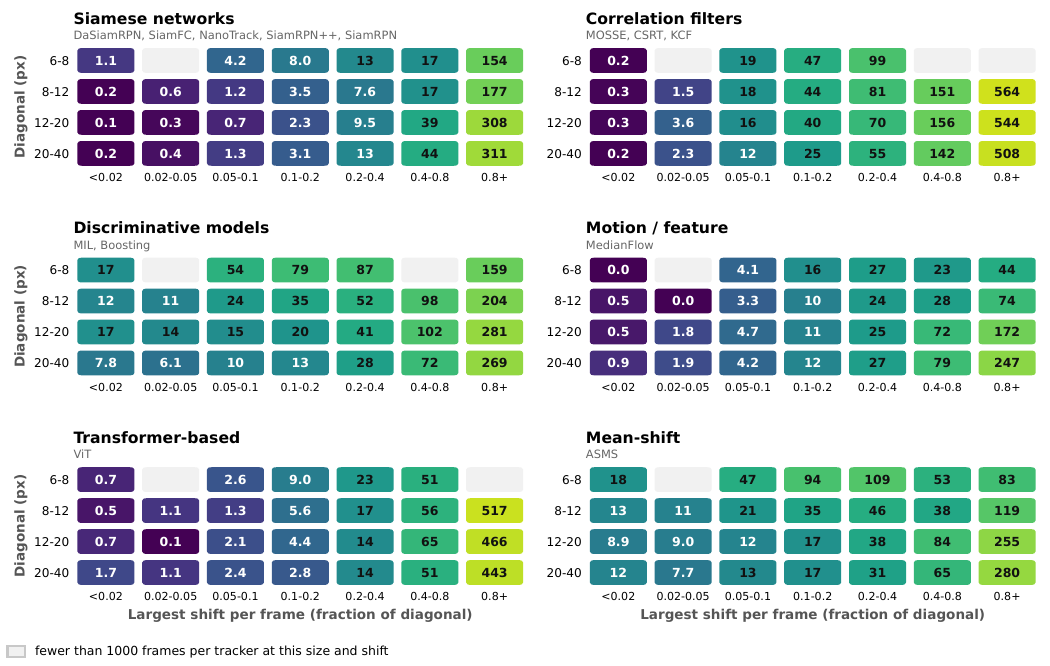}
    \caption{CST Anti-UAV: track loss by target size and target motion together, one panel per tracker family, in failures per 1000 evaluated frames (darker is more stable). Grey cells hold fewer than 1000 frames per tracker.}
    \label{fig:public_cst_size_motion}
\end{figure*}

\begin{figure*}[tp]
    \centering
    \includegraphics[width=0.32\linewidth]{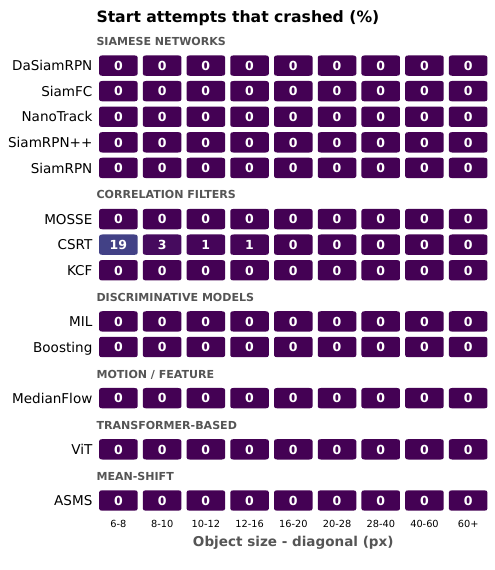}\hfill
    \includegraphics[width=0.32\linewidth]{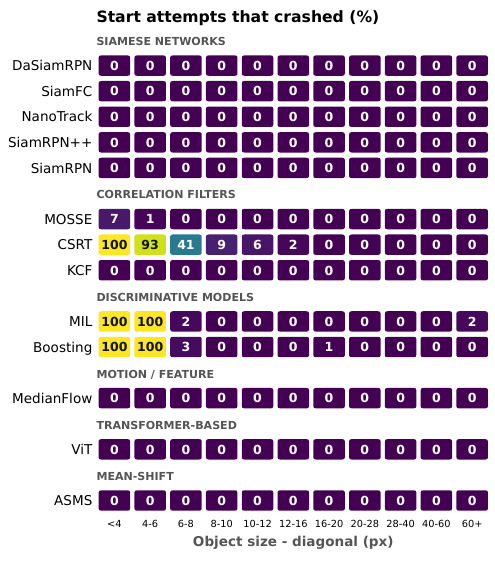}\hfill
    \includegraphics[width=0.32\linewidth]{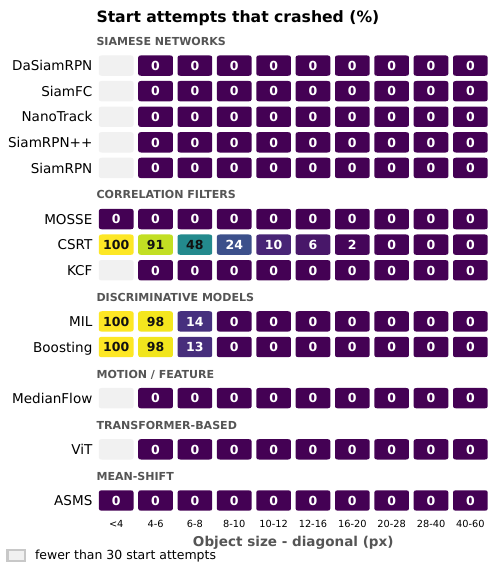}
    \caption{Share of start attempts that crashed, in percent, by target size, on Anti-UAV410 (left), Anti-UAV600 (center) and CST Anti-UAV (right). Anti-UAV300 has no figure because it has almost no targets below 8 pixels and hence almost no crashes. Grey cells hold fewer than 30 start attempts.}
    \label{fig:public_crashes_datasets}
\end{figure*}

Finally, \cref{tab:public_ar_eao} and \cref{fig:public_size_motion,fig:public_crashes} give the pooled results of the public benchmark experiment of \cref{subsec:public_benchmarks} in full, and \cref{fig:public_antiuav300,fig:public_antiuav300_size_motion,fig:public_antiuav410,fig:public_antiuav410_size_motion,fig:public_antiuav600,fig:public_antiuav600_size_motion,fig:public_cst,fig:public_cst_size_motion,fig:public_crashes_datasets} the results per dataset.

\newcommand{\tss}{\textsuperscript}

\begin{table}[htbp]
\centering
\caption{Parameters of CSRT. Current: the values used in our experiments.}
\begin{tabular}{lll}
\toprule
\textbf{Parameter} & \textbf{Current} & \textbf{Recommended} \\
\midrule
\multicolumn{3}{l}{\textit{Feature Selection}}      \\
use\_hog                & True  & True              \\
use\_gray               & True  & True              \\
use\_rgb                & False & False             \\
use\_color\_names       & False & False             \\
\midrule
\multicolumn{3}{l}{\textit{Window \& Robustness}}   \\
window\_function        & hann  & hann              \\
psr\_threshold          & 0.055 & 0.055             \\
padding                 & 2     & 3--4              \\
template\_size          & 100   & 100               \\
filter\_lr              & 0.02  & 0.02              \\
kaiser\_alpha           & 3.75  & 3.75              \\
\midrule
\multicolumn{3}{l}{\textit{Scale Adaptation}}       \\
background\_ratio       & 2     & 2                 \\
number\_of\_scales      & 50    & 33                \\
scale\_sigma\_factor    & 0.25  & 0.25              \\
scale\_model\_max\_area & 1024  & 1024              \\
scale\_lr               & 0.4   & 0.025--0.05       \\
scale\_step             & 1.05  & 1.02              \\
\bottomrule
\end{tabular}
\label{tab:csrt_parameters}
\end{table}

\begin{table}[ht]
\centering
\begin{threeparttable}
\caption{Configuration parameters for the Real-World Baseline.}
\label{tab:baseline_experimental_configuration}
\begin{tabular}{@{}ll@{}}
\toprule
\textbf{Parameter} & \textbf{Value} \\
\midrule
Supervision       & Supervised        \\
Repetitions       & 15\tnote{a}       \\
Skip Initialize   & 5 frames\tnote{b} \\
AR Sensitivity    & 30                \\
EAO Score Range   & 100--356          \\
Evaluation Metric & EAO curve         \\
\bottomrule
\end{tabular}
\begin{tablenotes}
\item[a] The toolkit stops after three runs if they give identical trajectories. Boosting and MIL, which can vary between runs, and SiamFC, whose first run crashed, ran all 15
\item[b] Number of frames skipped after tracking failure (IoU between ground truth and predicted bounding box = 0)
\end{tablenotes}
\end{threeparttable}
\end{table}

\begin{table*}[t]
\centering
\small
\setlength{\tabcolsep}{5pt}
\caption{Drone Tracking and Multi-Modal Datasets.}
\label{tab:tracking_datasets}
\begin{tabular}{@{}%
    >{\RaggedRight\arraybackslash}p{2.9cm}
    p{1.9cm}
    >{\RaggedRight\arraybackslash}p{2.0cm}
    p{1.4cm}
    p{1.7cm}
    >{\RaggedRight\arraybackslash}p{4.6cm}@{}}
\toprule
\textbf{Dataset} & \textbf{Size} & \textbf{Videos} & \textbf{Modality} & \textbf{Access} & \textbf{Focus} \\
\midrule
Anti-UAV300~\cite{anti_uav_original}     & 580k frames   & 318 sequence pairs & RGB + IR & Limited\tss{b} & Competition-based tracking evaluation \\
Anti-UAV410~\cite{anti_uav410}           & 438k frames   & 410 sequences & IR            & Limited\tss{b} & Tracking in the wild \\
Anti-UAV600~\cite{anti_uav600}           & 720k frames   & 600 sequences & IR            & Limited\tss{b} & Tracking; annotations for 199 sequences \\
CST Anti-UAV~\cite{xie2025cst}           & 240k frames   & 220 sequences & IR            & Limited\tss{b} & Tiny targets in complex scenes \\
Multi-view Drone~\cite{multi_view_drone} & 30.5 minutes  & Multiple      & RGB           & Public        & 3D trajectory estimation and tracking             \\
DUT Anti-UAV~\cite{anti_uav}             & 10,000 images & 20 sequences  & RGB           & Public        & Combined detection and tracking tasks             \\
MAV-VID~\cite{mav_vid}                   & -             & Multiple      & RGB           & Public        & Multi-setup tracking evaluation                   \\
MMAUD~\cite{mmaud}                       & 75GB          & Multiple      & Various       & Public        & Complete sensor fusion with LiDAR, radar, audio   \\
USC MCL~\cite{usc_mcl}                   & 30 clips      & 30 sequences  & RGB + IR      & Public        & Campus environment multi-modal                    \\
DrIFT~\cite{drift}                       & 95GB          & Multiple      & (S)RGB\tss{a} & Public        & Domain adaptation research                        \\
Aircraft Context~\cite{aircraft_context} & 11,000 frames & Static images & RGB           & Per request   & Aircraft classification                           \\
RFUAV~\cite{rfuav}                       & -             & Multiple      & RF            & Public        & Radio frequency detection                         \\
\hline
\multicolumn{6}{@{}l@{}}{\footnotesize \textsuperscript{a} Synthetic RGB} \\
\multicolumn{6}{@{}p{\dimexpr 14.5cm+10\tabcolsep\relax}@{}}{\footnotesize \textsuperscript{b} At the time of Experiments 1 to 4: not yet released, or hosted on Chinese cloud drives. Downloaded later and used in \cref{subsec:public_benchmarks}.} \\
\end{tabular}
\end{table*}

\begin{table*}[t]
\centering
\small
\caption{Drone Detection Datasets - Overview.}
\label{tab:detection_datasets}
\setlength{\tabcolsep}{5pt}
\begin{tabular}{@{}%
    >{\RaggedRight\arraybackslash}p{2.8cm}
    p{1.2cm}
    p{1.9cm}
    p{1.3cm}
    >{\RaggedRight\arraybackslash}p{2.6cm}
    >{\RaggedRight\arraybackslash}p{4.6cm}@{}}
\toprule
\textbf{Dataset} & \textbf{Images} & \textbf{Resolution} & \textbf{Modality} & \textbf{Access} & \textbf{Description} \\
\midrule
UAVDB~\cite{uavdb}                     & 18,061    & $\geq$1920$\times$1080 & RGB          & Public              & High-resolution dataset with automatic annotation using PIC technique \\
Drone Detection~\cite{drone_detection} & 56,821    & 640$\times$480         & RGB          & Public              & Multi-environment drone detection scenarios                           \\
Purdue UAV~\cite{purdue_uav}           & 70,250    & 1920$\times$1080       & RGB          & Public              & 50 video sequences from campus environment                            \\
Drone-vs-Bird~\cite{drone_vs_bird}     & 96,880    & Various                & RGB          & Agreement required  & Competition challenge dataset                                         \\
Flying Objects~\cite{flying_objects}   & 80,000    & 752$\times$480         & RGB          & Contact authors     & EPFL research dataset                                                 \\
IRBFD~\cite{irbfd}                     & 50,000    & Various                & IR           & Baidu only          & Largest infrared benchmark dataset                                    \\
SIRST-UAVB~\cite{sirst_uavb}           & 3,000     & 640$\times$512         & MWIR         & Public              & Small infrared target detection focus                                 \\
IRSTD-1k~\cite{irstd1k}                & 1,001     & Various                & IR           & Public              & Realistic infrared detection scenes                                   \\
VisioDECT~\cite{visiodect}             & 20,924    & 852$\times$480         & RGB          & IEEE subscription   & Six different drone models                                            \\
Det-Fly~\cite{det_fly}                 & 13,000    & Various                & RGB          & Public              & UAV-to-UAV capture scenarios                                          \\
UAV-Eagle~\cite{uav_eagle}             & 510       & Full HD                & RGB          & Public              & Unconstrained environment flight                                      \\
Sim2Air~\cite{sim2air}                 & 116,500   & 604$\times$604         & S-RGB\tss{a} & Public              & Synthetic detection benchmark                                         \\
\hline
\multicolumn{2}{l}{\footnotesize \textsuperscript{a} Synthetic RGB}
\end{tabular}
\end{table*}

\begin{table*}[t]
    \centering
    \caption{Accuracy (A), robustness (R) and expected average overlap (EAO)~\cite{VOT2015} of the 13 trackers on the public benchmarks (supervised mode, one repetition, EAO over sequence lengths of 100 to 356 frames). R is the length-weighted mean number of re-initializations per sequence and counts track losses and tracker crashes. Trackers are ordered by their mean EAO; the best value of each column is in bold.}
    \label{tab:public_ar_eao}
    \small
    \setlength{\tabcolsep}{4.5pt}
    \begin{tabular}{l ccc ccc ccc ccc}
        \toprule
        & \multicolumn{3}{c}{Anti-UAV300} & \multicolumn{3}{c}{Anti-UAV410} & \multicolumn{3}{c}{Anti-UAV600\tss{a}} & \multicolumn{3}{c}{CST Anti-UAV} \\
        \cmidrule(lr){2-4} \cmidrule(lr){5-7} \cmidrule(lr){8-10} \cmidrule(lr){11-13}
        Tracker & A & R & EAO & A & R & EAO & A & R & EAO & A & R & EAO \\
        \midrule
        SiamRPN++ & 0.716 & \textbf{7.84} & \textbf{0.182} & 0.694 & 12.51 & 0.141 & \textbf{0.647} & 18.21 & 0.103 & \textbf{0.591} & 22.18 & 0.074 \\
        NanoTrack & \textbf{0.726} & 8.13 & 0.176 & \textbf{0.702} & \textbf{12.02} & \textbf{0.142} & 0.612 & \textbf{16.45} & \textbf{0.104} & 0.537 & \textbf{19.54} & \textbf{0.076} \\
        SiamRPN & 0.707 & 9.05 & 0.167 & 0.689 & 13.09 & 0.136 & 0.599 & 17.41 & 0.100 & 0.518 & 22.57 & 0.064 \\
        SiamFC & 0.721 & 9.16 & 0.163 & 0.684 & 13.25 & 0.133 & 0.632 & 19.18 & 0.098 & 0.548 & 24.33 & 0.064 \\
        DaSiamRPN & 0.691 & 9.17 & 0.161 & 0.668 & 13.26 & 0.131 & 0.592 & 17.22 & 0.099 & 0.504 & 22.72 & 0.062 \\
        MedianFlow & 0.586 & 9.71 & 0.156 & 0.520 & 15.90 & 0.113 & 0.478 & 20.73 & 0.087 & 0.451 & 25.77 & 0.065 \\
        CSRT & 0.673 & 10.91 & 0.149 & 0.633 & 16.41 & 0.116 & 0.590 & 31.02\tss{b} & 0.064 & 0.541 & 34.16\tss{b} & 0.047 \\
        ViT & 0.588 & 9.87 & 0.136 & 0.542 & 16.51 & 0.097 & 0.553 & 21.73 & 0.082 & 0.503 & 29.68 & 0.050 \\
        Boosting & 0.689 & 14.89 & 0.118 & 0.657 & 21.99 & 0.095 & 0.591 & 38.79\tss{b} & 0.054 & 0.537 & 38.95\tss{b} & 0.042 \\
        ASMS & 0.620 & 12.98 & 0.119 & 0.547 & 20.40 & 0.085 & 0.513 & 29.92 & 0.058 & 0.366 & 38.26 & 0.028 \\
        MIL & 0.625 & 10.88 & 0.131 & 0.591 & 22.86 & 0.076 & 0.511 & 42.25\tss{b} & 0.038 & 0.487 & 46.57\tss{b} & 0.026 \\
        KCF & 0.644 & 22.05 & 0.086 & 0.573 & 38.49 & 0.056 & 0.521 & 50.18 & 0.042 & 0.397 & 57.34 & 0.025 \\
        MOSSE & 0.610 & 30.41 & 0.058 & 0.511 & 46.51 & 0.041 & 0.449 & 58.95 & 0.030 & 0.280 & 63.95 & 0.017 \\
        \bottomrule
    \end{tabular}

    \vspace{2pt}
    \footnotesize
    \textsuperscript{a} The 199 annotated sequences of the training and validation splits. \quad
    \textsuperscript{b} Of these, 3.6 to 14.0 re-initializations per sequence are crashes when starting on a small target (\cref{fig:public_crashes}).
\end{table*}

\end{document}